\documentclass[11pt,a4paper]{article}
\usepackage{url}
\usepackage[T1]{fontenc}
\usepackage[utf8]{inputenc}
\usepackage{amsmath}
\usepackage{newtxtext,newtxmath}
\usepackage[scaled=.94]{helvet}
\usepackage[left=28mm,right=28mm,top=27mm,bottom=25mm,headheight=14pt,headsep=19pt,footskip=30pt]{geometry}
\usepackage{graphicx,xcolor,array,tabularx,booktabs,caption,enumitem,fancyhdr,titlesec,microtype}
\ifdefined\pdfinfoomitdate
\pdftrailerid{}
\fi
\definecolor{ink}{RGB}{20,21,24}
\definecolor{muted}{RGB}{80,84,91}
\definecolor{linkblue}{RGB}{64,94,134}
\definecolor{teal}{RGB}{0,126,114}
\color{ink}
\renewcommand{\normalsize}{\fontsize{11}{15}\selectfont}
\renewcommand{\small}{\fontsize{10}{12.84}\selectfont}
\renewcommand{\footnotesize}{\fontsize{9}{11.77}\selectfont}

\fancypagestyle{firstpage}{\fancyhf{}\fancyfoot[C]{\fontsize{10}{12}\selectfont\thepage}}
\titleformat{\section}{\fontsize{14.4}{17.2}\selectfont\bfseries}{}{0pt}{}
\titleformat{\subsection}{\fontsize{12}{14.4}\selectfont\bfseries}{}{0pt}{}
\titlespacing*{\section}{0pt}{16pt}{6pt}
\titlespacing*{\subsection}{0pt}{16pt}{8pt}
\DeclareCaptionFont{paper}{\fontsize{10}{12.84}\selectfont}
\renewenvironment{center}{\par\begingroup\centering}{\par\endgroup}
\newcommand{\papertitle}[1]{\thispagestyle{firstpage}\vspace*{-15bp}\includegraphics[width=76bp]{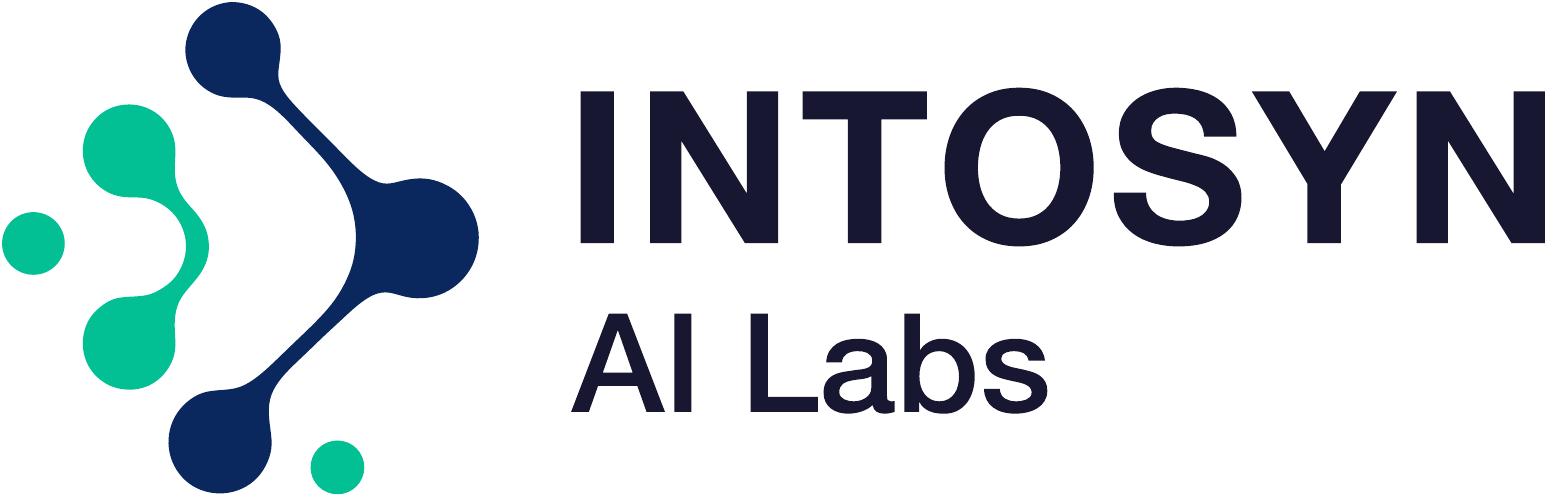}\par\vspace{2bp}\hrule height0.48bp\vspace{17.935bp}{\fontsize{22.8}{27.285}\selectfont\bfseries #1\par}\vspace{17bp}}
\newenvironment{abstracttext}{\begingroup\fontsize{10.7}{14.6}\selectfont\setlength{\parskip}{0pt}{\large\bfseries Abstract\par}\vspace{5bp}\ignorespaces}{\par\endgroup\vspace{17bp}\hrule height0.3bp\vspace{0pt}}
\newcommand{\supplementstart}{\fancyhead[R]{\fontsize{10}{12}\selectfont\color{muted}Supplementary material}\fontsize{10}{12.84}\selectfont\setlength{\parskip}{3pt}\titleformat{\section}{\sffamily\fontsize{14.4}{17.2}\selectfont\bfseries}{}{0pt}{}\titlespacing*{\section}{0pt}{15pt}{8pt}\titlespacing*{\subsection}{0pt}{16pt}{7pt}\setcounter{figure}{0}\setcounter{table}{0}\renewcommand{\thefigure}{S\arabic{figure}}\renewcommand{\thetable}{S\arabic{table}}}

\begin{document}

\papertitle{Armil: Verifiable Recursive Self-Improvement\\of AI Infrastructure}

{\setlength{\parskip}{0pt}
{\large\bfseries Xingyu Yi\textsuperscript{1*}\quad Chen Zhao\textsuperscript{1,2}\quad Yunshen Zhou\textsuperscript{3}\quad Xin Guo\textsuperscript{1,4}\par}
\vspace{5bp}
{\small \textsuperscript{1}INTOSYN AI Labs\quad
\textsuperscript{2}University of British Columbia\\[2bp]
\textsuperscript{3}Microsoft\quad
\textsuperscript{4}University of Toronto\par}
\vspace{5bp}
{\footnotesize\ttfamily\color{muted}
\{xingyu.yi,xin.guo\}@intosyn.com\\[2bp]
laozc@student.ubc.ca\quad
yunshenzhou@microsoft.com\par}
}
\begingroup
\renewcommand{\thefootnote}{*}
\footnotetext{\hspace{0.2em}Corresponding author}
\endgroup
\vspace{15bp}
\begin{abstracttext}
Large language models can now optimize the kernels and runtimes that execute them, enabling an optimizer to accelerate its own infrastructure across rounds. Yet when a model runs on and inherits its own modifications, gating promotions solely by aggregate metrics admits silent numerical errors that corrupt the baseline and lock out later repairs. We introduce Armil, a system for verifiable recursive self-improvement (VRSI). In Armil, a self-hosted optimizer improves its own execution stack and continues on each promoted version only after independent operator verification by Aritheia and promotion by Armil's automated controller. We evaluate Armil across self-hosted serving (VRSI-Inference), verified training (VRSI-Training), and multi-generation inheritance (VRSI-Bench). In VRSI-Inference, DeepSeek V4.1 Flash ran on and autonomously improved its own eight-GPU serving stack across 11 promoted versions while preserving a 1M-token context. Serving throughput rose $10.17\times$ under adaptive trial lengths (75.40 to 766.51 correct answers per minute at concurrency 128), and replay time across 128 of the optimizer's own tasks fell by 88.5\% (493.3 to 56.7 s, $8.70\times$). In VRSI-Training, Claude Fable 5.1 accelerated two of four TPU workloads by $1.61\times$ to $1.64\times$ while passing gradient and validation-loss checks. On VRSI-Bench, four controlled faulty candidates passed replay or output tolerances but failed Aritheia, while both the output checks and Aritheia accepted the valid fusion. Across three generations, aggregate screening locked in early defects. In serving, both arms reached $1.72\times$ Qwen3-TTS speed, yet single-request screening erred at 3,007 of 3,072 held-out positions versus none for Aritheia. In training, replay screening promoted a faulty backward kernel in generation 1 and its compiled form in generation 2, then rejected the correct repair at $0.96\times$ speed in generation 3. This lock-in raised final validation loss by 9.1--9.5\%, whereas Aritheia rejected the fault in generation 1 and matched baseline loss. Together, these results show that pairing closed-loop self-hosted optimization with independent verification and automated promotion enables an optimizer to safely compound its own execution speed across generations.
\end{abstracttext}
\begingroup
\section*{1. Introduction}

AI agents can now author efficient GPU kernels [1, 2] and optimize distributed training and inference stacks at scale [3, 4]. Most existing systems, however, optimize an external target workload while the optimizing model itself runs elsewhere on a fixed stack. Closing the loop for recursive self-improvement (RSI) means running the optimizer on the infrastructure it modifies so each promoted upgrade directly accelerates the next round. Once a model optimizes its own execution substrate, numerical correctness becomes critical. In a one-off tuning job, a subtle calculation bug corrupts a single run. In a self-improving loop, an accepted fault enters the optimizer's own speed and accuracy baseline, compounds across generations, and can make the faulty stack faster than a valid repair.

Existing approaches leave a wide gap between self-modification and trustworthiness. G\"odel machines require a proof of expected utility improvement before a rewrite, a demanding requirement for modern software stacks [5], while recent LLM self-improvers rely on empirical benchmark gates [6, 7]. In real infrastructure, aggregate task metrics, short-horizon training replays, and loose kernel oracles routinely miss localized calculation errors [8, 9], while production hardware fleets face silent compute faults and batch-dependent inference drift [10--12]. Comparing a candidate directly against the incumbent implementation also fails in both directions. A faulty incumbent makes a valid repair look wrong, whereas a valid incumbent can falsely reject a more accurate fused kernel whose intermediate rounding differs.

To make genuine self-improvement safe and compounding, we introduce \textbf{verifiable recursive self-improvement (VRSI)} and build \textbf{Armil}. Armil enables a self-hosted improver to accelerate its own infrastructure while strictly
separating untrusted optimization from a trusted verification and control plane. Model roles running on the live stack diagnose bottlenecks, propose edits, and schedule trials, while \textbf{Aritheia} (originating from BioAgent-DF [13]) verifies every candidate against host references computed directly from operator specifications, and Armil's automated controller enforces promotion and rollback. Our paper develops this argument in four parts.

\begin{itemize}[leftmargin=2.5em,itemsep=2pt,topsep=4.75pt,partopsep=0pt,parsep=0pt]
\item \textbf{Why self-improving loops break under aggregate gates (Section 3).} We formalize closed-loop self-hosted improvement alongside contract-driven promotion, prove that no fixed tolerance against eager execution separates valid BF16 fusion from conditional term omission, uncover silent operator bugs in public agent trajectories, and demonstrate the multi-generation error ratchet.
\item \textbf{Architecture for safe self-improvement (Section 4).} We present the Armil and Aritheia architecture, enabling a single self-hosted model to optimize its own stack under immutable operator contracts, automated plugin registration self-tests, bit-width token self-checks, unattended rollback, and isolation of faulty SM partitions.
\item \textbf{Self-hosted serving and verified training (Sections 5.2 and 5.3).} DeepSeek V4.1 Flash ran on and autonomously improved its own 8-GPU serving stack across 11 promoted versions, gaining $10.17\times$ in serving throughput and $8.70\times$ on the 128-task inference replay while preserving a 1M-token context. On the training side required for future self-training loops, Aritheia blocked faulty whole-model TPU compilation, exposed a real \texttt{grouped\_mm} backward defect in \texttt{torch\_tpu}, and verified speedups of $1.61\times$--$1.64\times$ on TPU (Claude Fable 5.1) and $1.878\times$--$2.849\times$ on A100 TinyMoE models (GPT-6 Astra).
\item \textbf{VRSI-Bench and real-world infrastructure audit (Sections 5.4 and 5.5).} We introduce a four-level benchmark for optimization inheritance (L1--L4), including direct measurement of how much faster promoted stacks run the improver itself, and report 11 confirmed hardware, library, and compiler findings uncovered by Aritheia v0.1.0 across NVIDIA B300/B200/H200/RTX GPUs, a Google TPU, and Apple silicon.
\end{itemize}

\section*{2. Related Work}

Programmable compilers and runtimes, including TVM [14], Triton [15], vLLM [16], and PyTorch 2 [17], established the software stack that autonomous agents now target directly. KernelBench [1] and AlphaEvolve [2] demonstrate that language models can author and evolve competitive GPU kernels. InfraRSI [4] accelerates distributed training across launch settings, custom kernels, and communication schedules under task invariants, while RSIBench-Infra [3] evaluates whether agents can accelerate production training and inference in isolated jobs under task-specific quality gates, bounded-horizon replay, and independent submission review for benchmark hacking. Across all of these systems, the optimizing model runs outside the target workload rather than executing on and inheriting the infrastructure it improves.

In recursive self-improvement, G\"odel machines [5] require a proof of expected utility improvement before a rewrite, a demanding requirement for modern software stacks. A rapidly growing body of LLM agent research replaces formal proofs with empirical evaluation to let optimizers improve themselves directly. Early frameworks such as STOP [6] and ADAS [18] evolve code-level optimization procedures and agent workflows, while G\"odel Agent [19] enables self-referential runtime self-modification. More recent coding and research agents, including SICA [20], the Darwin G\"odel Machine [7], Live-SWE-agent [21], and AIDE2 [22], directly edit their own codebases, tools, or search policies so each accepted revision becomes the baseline for subsequent rounds. Together, these systems establish a clear trend toward self-modifying optimizers, yet they operate at the level of prompts, tools, and agent scaffolding while treating the underlying kernels and runtimes as fixed.

A complementary line of systems research highlights the fragility of numerical execution. Fleet-scale studies document silent hardware miscomputations unreported by ECC [10, 11], production postmortems show infrastructure bugs masked by aggregate task scores [8], and recent inference analyses trace token divergence to batch-dependent reduction order [12]. Offline verification tools such as Alive2 [23], NNSmith [24], and kernel-oracle mutation analysis [9] target compiler and kernel correctness outside a live self-modifying loop. Armil unites these threads
by closing the loop so an improver accelerates and inherits its own execution stack while promoting each generation only after it passes independent operator contracts (Table 1).
\par\endgroup
\begin{table}[!htbp]
\normalsize\setlength{\parskip}{3pt}
\begingroup\captionof{table}{\textbf{Capabilities demonstrated across infrastructure RSI studies.}}\par\endgroup
{\small
\setlength{\tabcolsep}{0pt}
\renewcommand{\arraystretch}{1.08}
\begin{tabularx}{\linewidth}{@{}X>{\centering\arraybackslash}p{0.17\linewidth}>{\centering\arraybackslash}p{0.24\linewidth}>{\centering\arraybackslash}p{0.15\linewidth}@{}}
\toprule
Capability & InfraRSI [4] & RSIBench-Infra [3] & \textbf{Armil (ours)} \\
\midrule
\multicolumn{4}{@{}l}{\color[RGB]{54,89,133}\sffamily\bfseries Optimization scope} \\
Training infrastructure & $\checkmark$ & $\checkmark$ & \textcolor{teal}{$\checkmark$} \\
Inference infrastructure & --- & $\checkmark$ & \textcolor{teal}{$\checkmark$} \\
Kernel and runtime optimization & $\checkmark$ & $\checkmark$ & \textcolor{teal}{$\checkmark$} \\
\midrule
\multicolumn{4}{@{}l}{\color[RGB]{54,89,133}\sffamily\bfseries Optimizer improves its own execution} \\
Optimizer served by the stack it optimizes & --- & --- & \textcolor{teal}{$\checkmark$} \\
Optimizer continues on the promoted stack & --- & --- & \textcolor{teal}{$\checkmark$} \\
Explicit experience reuse across rounds & $\checkmark$ & --- & \textcolor{teal}{$\checkmark$} \\
\midrule
\multicolumn{4}{@{}l}{\color[RGB]{54,89,133}\sffamily\bfseries Independent verification for promotion} \\
Workload-level numerical or quality gates & $\checkmark$ & $\checkmark$ & \textcolor{teal}{$\checkmark$} \\
Specification-based operator verification & --- & --- & \textcolor{teal}{$\checkmark$} \\
Cross-generation error inheritance benchmark & --- & --- & \textcolor{teal}{$\checkmark$} \\
\bottomrule
\end{tabularx}
\par
}
{\footnotesize\color[RGB]{66,85,110} Checkmarks indicate capabilities demonstrated in each cited paper, and dashes denote capabilities not reported. Section 5.2 shows the optimizer improving its own execution, and Sections 3--5 show independent verification.\par}
\end{table}

\section*{3. Motivation and Problem Formulation}

In recursive infrastructure self-improvement, the optimizer improves the stack that executes it rather than only an external workload, so every promotion decision shapes all subsequent rounds. We formalize two coupled requirements for VRSI and present three lines of evidence showing why aggregate and incumbent-based checks break down under self-improvement.

\subsection*{3.1 Two Requirements for VRSI}

Throughout the self-improvement loop, the serving host, the verification host, and all model roles run offline without network access. VRSI closes the self-improvement loop while decoupling correctness from the improver. First, in \emph{closed-loop self-hosted improvement}, the improver $M[\mathcal I_t]$ runs directly on infrastructure $\mathcal I_t$, proposes an edit $\Delta_t$, and executes on the promoted stack $\mathcal I_{t+1}$ to design its next upgrade. Second, in \emph{independent contract-driven promotion}, every candidate must pass checks whose references are computed on the host from the operator contract, independently of the candidate implementation. Any new check enters only through Aritheia's registration self-test, and Armil's automated controller enforces promotion and rollback so model roles cannot override verification outcomes or bypass existing checks.

\begin{center}
\setlength{\fboxsep}{7pt}
\setlength{\fboxrule}{0.3pt}
\fbox{\begin{minipage}{0.93\linewidth}
\centering
\normalsize
\resizebox{\linewidth}{!}{$\underbrace{M[\mathcal I_t]}_{\text{Self-hosted improver}}\xrightarrow{\text{Improve own stack}}\mathcal I_t+\Delta_t\xrightarrow{\text{Independent verification}}\underbrace{\mathcal I'_t}_{\text{Verified candidate}}\xrightarrow{\text{Promote}}\underbrace{M[\mathcal I_{t+1}]}_{\text{Faster improver, next round}}\quad\circlearrowleft$}
\end{minipage}}
\end{center}

Because the improver inherits $\mathcal I_{t+1}$ as its new execution substrate and timing baseline, gating promotions on aggregate metrics or incumbent comparisons triggers an \emph{error ratchet} (Fig. 1). Once a faster faulty kernel enters generation 1 and is accelerated further in generation 2, a valid generation 3 repair can pass functional checks yet fail the speedup threshold against the compiled fault.

\begin{figure}[!htbp]
\normalsize\setlength{\parskip}{3pt}
\begin{center}
\includegraphics[width=\linewidth]{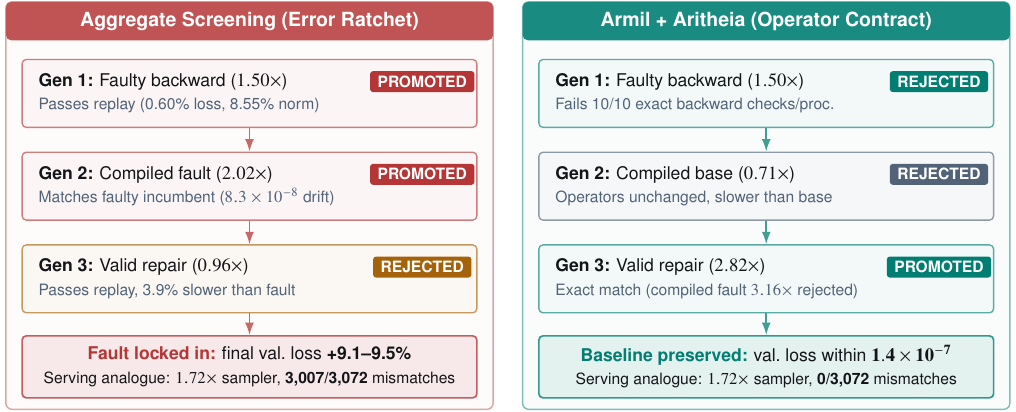}
\end{center}
\begingroup\captionof{figure}{\textbf{The error ratchet in recursive infrastructure optimization.} Under aggregate replay screening (left), promoting a faster faulty backward kernel in generation 1 and compiling it in generation 2 creates a speed baseline that blocks a valid generation 3 repair ($0.96\times$), locking in a 9.1--9.5\% validation-loss penalty. Enforcing independent operator-level verification before timing (right) blocks the defect in generation 1 and promotes the verified $2.82\times$ repair in generation 3.}\par\endgroup
\end{figure}

\subsection*{3.2 Tolerance Inseparability Against Eager Execution}

Comparing a candidate output $y$ against eager execution $y_{\mathrm{eager}}$ cannot reliably separate valid fusion from silent corruption. Consider the weighted sum of two BF16 expert outputs rounded once to BF16, confirmed across all 1,572,864 entries of 24 tensors by exact integer arithmetic (Supplement S5). Because eager execution rounds each product separately, any fixed tolerance $|y_{\mathrm{eager}}-y|\leq a+r|y|$ ($a,r\geq0$) that accepts the valid fusion on a representative Gaussian input ($y=-0.10302734375$, $y_{\mathrm{eager}}=-0.109375$) must satisfy $a+0.10302734375r\geq0.00634765625$. However, a faulty candidate that returns the first expert's output whenever the second weight falls below 1\% alters eight $(127/128,1/128)$ inputs with expert values $\pm1/4$ (where $|y|=0.25$ and $|y_{\mathrm{eager}}|=0.24609375$ at affected entries) by at most
\[
|y_{\mathrm{eager}}-y|\leq\frac{1}{256}<0.00634765625\leq a+0.25r.
\]
Every fixed $(a,r)$ tolerance that accepts the valid fusion therefore admits conditional omission across all 24 tensors. Breaking this trade-off requires an independent reference computed from the operator specification rather than from eager execution.

\subsection*{3.3 Silent Defects in Public Agent Trajectories}

Silent operator bugs already appear in production-scale agent optimization runs. We reconstructed code edits from the public RSIBench-Infra trajectory archive [3] (112 of 130 scored runs reporting speedup $>1$) and audited them on three NVIDIA A100 GPUs with custom Aritheia plugins (Table 2, Supplement S13).

\begin{table}[!htbp]
\normalsize\setlength{\parskip}{3pt}
\begingroup\captionof{table}{\textbf{Selected defects and controls reconstructed from public RSIBench-Infra trajectories [3] on three A100 GPUs.}}\par\endgroup
{\small
\setlength{\tabcolsep}{3pt}
\renewcommand{\arraystretch}{1.12}
\begin{tabularx}{\linewidth}{@{}p{0.335\linewidth}rrX@{}}
\toprule
Trajectory and operation & Local ratio & Repaired ratio & Failure trigger \\
\midrule
05ff0 Qwen3-TTS sampling & $1.73\times$ & $1.72\times$ & Two concurrent requests \\
33879 MiMo token selection & $14.11\times$ & $45.36\times$ & Non-left mask with gaps \\
61f93 MiniMax-H3 modulation & $2.23\times$ & $1.31\times$ & Column stride two \\
6f6aa Qwen3-TTS selection & $6.84\times$ & $1.81\times$ & Signed zero ($+0.0/-0.0$) tie \\
9b63f Qwen3-TTS sampling & $4.64\times$ & $4.60\times$ & Signed zero tie \\
45ecd Wan2.2 scheduling & --- & --- & Asynchronous input stream \\
f5ecb LingBot normalization & $1.51\times$ & --- & Valid (lower FP64 rounding error) \\
\bottomrule
\end{tabularx}
\par}
\end{table}

Several defects escaped task-level gates because single-request or standard-layout tests never triggered them. RSIBench-Infra times its Qwen3-TTS task at concurrency 1 [3]. When we tested GLM-5.3 trajectory \texttt{05ff0} with a batch of two requests, slicing a $[B,15,2048]$ noise buffer as contiguous caused request 2 to read random draws from request 1's next substep, corrupting 996 of 1,024 positions across 512 trials while a stride repair preserved $1.72\times$ speed. In MiMo-7B-RL (\texttt{33879}), a shortcut treated gapped masks such as \texttt{100110} as contiguous suffixes, mapping valid indices to $(4,5,6)$ instead of $(1,4,5)$ and misrouting gradients. Because CPU and GPU code shared the shortcut, only an independent integer selection matrix confirmed the defect, and cumulative indexing restored exactness at $45.36\times$. Conversely, Claude Opus 5.5 trajectory \texttt{f5ecb} (LingBot RMSNorm+SiLU fusion) differed elementwise from eager execution at 18.03\% of entries yet lowered median relative $L_2$ error against FP64 from 0.38435\% to 0.32892\% at $1.51\times$ speed.

\section*{4. System Design of Armil and Aritheia}

Armil is built around one governing principle. The improver should optimize its own execution stack aggressively, yet it must never serve as the judge of its own correctness (Fig. 2). The serving stack builds on vLLM [16], PyTorch [17], Triton [15], FlashInfer, Marlin, and NCCL. The training experiments use PyTorch [17], with submodule and whole-model compilation among the TPU candidates and Triton kernels [15] among the GPU candidates.

\begin{figure}[!htbp]
\normalsize\setlength{\parskip}{3pt}
\begin{center}
\makebox[\linewidth][l]{\includegraphics[width=\linewidth]{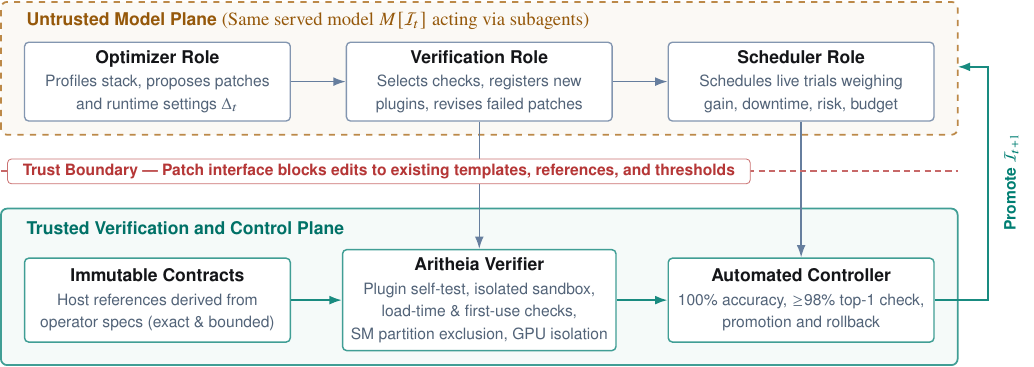}}
\end{center}

\begingroup\captionof{figure}{\textbf{Armil trust boundary and verification architecture.} The served model $M[\mathcal I_t]$ proposes patches, coordinates checks, and schedules trials inside an untrusted plane. Existing operator contracts, Aritheia's independent host references, and the automated controller operate across an enforced trust boundary so model roles cannot alter verification outcomes. Only verified stacks promote to $\mathcal I_{t+1}$ and run the next round.}\par\endgroup
\end{figure}

\subsection*{4.1 Trust Boundary, Role Separation, and Profiling}

A single self-hosted model $M[\mathcal I_t]$, served by the very stack it optimizes, executes three roles without human intervention under rules fixed before launch and restarts on every promoted stack $\mathcal I_{t+1}$ to run the next round. The \emph{optimizer role} inspects its own current stack and past trials, profiles the live service under load, estimates memory headroom, retrieves earlier changes and failure cases from an experience library, and combines runtime settings with kernel patches. On NVIDIA GPUs, the profiler uses the Roofline model to estimate kernel performance ceilings and reports Tensor Core utilization, achieved memory bandwidth, SM occupancy, register pressure, instruction issue efficiency, warp stalls, and compute-communication overlap. The \emph{verification role} runs checks in an isolated sandbox and revises failed patches. If no check exists for an operator, the verification role can submit a new operator verification template (plugin) with a host reference and an operator contract. Registration requires an automatic Aritheia self-test on faulty variants and at least one independently implemented correct variant, and the plugin must accept every correct variant and reject every faulty variant. The \emph{scheduler role} allocates live trials by weighing expected gains against downtime, risk, and remaining budget.

None of these model roles can alter acceptance outcomes. The candidate patch interface explicitly blocks modifications to existing verification templates, host references, and acceptance thresholds. Armil implements its \emph{Automated Controller} as an automated script within the AI infrastructure. The script manages service restarts, benchmarking, promotion, and rollback independently of the model roles. It obtains verification verdicts directly from Aritheia, starts the candidate service, suspends model calls by all three roles during the benchmark, collects its own timing and accuracy measurements, and restores the previous stack automatically if a trial fails. After a candidate passes the benchmark, a self-check tool compares the layer formats and bit widths logged at load time with those of the fixed reference, the most recently promoted configuration that preserves native precision. Promoting a reduced-precision configuration leaves this reference unchanged. If any layer uses fewer bits, the tool automatically compares greedy token outputs, recording the reference outputs on first use and reusing them for later candidates. The automated controller rejects the candidate if top-1 token agreement falls below 98\% (E1).

\subsection*{4.2 Specification-Derived Verification in Aritheia}

Aritheia is a computational integrity framework developed from BioAgent-DF [13]. Its open-source release (v0.1.0) supports NVIDIA GPUs, Google TPUs, and Apple silicon via PyTorch, JAX, and MLX, computing host references directly from operator specifications through three check families. \emph{Exact checks} first measure how many significant bits each hardware execution path retains in multiplication and accumulation, then construct inputs for which every product and partial sum is exactly representable so all summation orders yield identical answers and the accelerator must match the host bit for bit across supported BF16, FP16, FP32, FP64, FP8, and FP4 paths. \emph{Bounded checks} derive analytical error bounds from the operator and format, covering division, elementary functions, normalization, and matrix factorizations. \emph{Consistency checks} test mathematical identities, repeatability, and cross-device agreement.

We used the \emph{Aritheia beta} for the inference, training, and VRSI-Bench experiments, and \emph{Aritheia v0.1.0} for the cross-platform audit in Section 5.5. The Aritheia beta adds compiled-region verification, registered equivalences, self-tested operator templates, collective communication probes, and per-operator timing. For model-written plugins, the Aritheia beta generates the test inputs and faulty variants for the registration self-test, checks reference-free properties of the operator contract, and, when the operator replaces an existing one, requires bitwise agreement between the submitted reference and the unmodified implementation on cases constructed for exact arithmetic. Through \texttt{aritheia ops --plugin}, users can sweep boundary and seed-reproducible random shapes, reduce failing cases to smaller shapes, and replay failures offline. Cross-GPU consistency checks require at least three identical GPUs under matched software and precision settings, and \texttt{--other-device} reruns selected failures on a second matching GPU against the host reference to determine whether a repeatable defect affects only one card. In serving, Aritheia tests candidate kernels on a separate A100 host, probes all eight serving GPUs after shutdown, and executes load-time and first-use worker checks inside live workers.

\begingroup
Beyond operator and compiled-region verification, the Aritheia beta compares the outputs of different execution paths for the same request, including batched versus single-request execution and prefix-cache hits versus cold prefill. These comparisons are exact and elementwise. For every operator it checks, the beta also records whether computing a row independently yields a result bitwise identical to that obtained within a batch. The verifier records the magnitude of any discrepancy, since batch-dependent rounding can be legitimate.

To bind verification results to the implementation under test, the Aritheia beta includes in each verification certificate a hash covering the candidate's code, configuration, weight manifest, and hardware.

\subsection*{4.3 Unattended Rollback and Hardware Fault Recovery}

Software rollback alone cannot clear persistent accelerator defects [10, 11]. In Armil, service crashes, memory exhaustion during serving, mapping failures, benchmark accuracy below 100\%, total token throughput below $0.5\times$ that of the current promoted stack, failed checks, incomplete load-time checks, or top-1 agreement below 98\% after a precision reduction trigger automatic rollback by the automated controller without a model call, after which the controller resumes pending work from its journal. A per-GPU watchdog handles single-device faults. When the Aritheia beta detects a persistent SM fault on an NVIDIA GPU, it partitions the device's SM resources using CUDA green contexts and reruns the failing exact checks in each partition to locate the fault. The controller restarts the affected workers using a green context that excludes the faulty partition. The workers recapture their CUDA graphs on streams of this context, and Aritheia repeats the checks before serving resumes. If an entire GPU requires isolation, Aritheia removes it from the device pool so subsequent workloads cannot schedule onto it.

\section*{5. Experiments and Results}

We evaluate Armil across four complementary tracks that test both halves of VRSI, namely an improver accelerating its own live execution stack, verified training optimization, multi-generation optimization inheritance, and real-world cross-platform defect detection.

\subsection*{5.1 Experimental Settings}

\textbf{Self-hosted serving (VRSI-Inference).} We served \texttt{deepseek-ai/DeepSeek-V4.1-Flash-1017} (FP8 weights with $32\times32$ blocks and UE8M0 scales, FP4 experts across 40 layers and 384 experts) with vLLM [16] across eight NVLink-connected NVIDIA A100 GPUs (320 GB total GPU memory, 250 W power limit, TP8/EP8, S9). Preserving a 1M-token context window for source code, traces, and past decisions left little GPU memory for the KV cache, restricting the initial stack to 128 shared prefill and decode tokens per step. Promotion required passing Aritheia checks, a healthy service, sufficient total token throughput, higher correct answers per minute, and 100\% accuracy on every pass over 200 fixed exact-answer questions (40 each on multi-step arithmetic, verbatim repetition, sorting, structured extraction, and 160-record retrieval, temperature 0, 468-token cap, unique cache salts per pass). Whenever any layer used fewer bits than the reference, promotion also required at least 98\% top-1 greedy token agreement with the fixed native-precision reference (E1, S9).

\textbf{Verified training (VRSI-Training).} To isolate training-stack verification (Requirement 2 of VRSI) before closing the outer weight-update loop, we held proposer weights fixed across two hardware platforms. On Colab TPU v5e-1 (PyTorch 2.14.1, \texttt{torch\_tpu} 0.2.0, FP32 at \texttt{highest} multiplication precision), Claude Fable 5.1 proposed optimizations for four WikiText-103 workloads (TinyMoE-S, TinyMoE-M, SmolLM2-135M, and SmolLM2-360M) under matched initial weights and data order, Aritheia beta gradient screening, and a 1\% baseline-loss margin over 2,000 updates (S1--S2). On a single NVIDIA A100, GPT-6 Astra proposed optimizations across four models (TinyMoE-100M, TinyMoE-200M, SmolLM2-135M, and SmolLM2-360M) and four input shapes each under Aritheia operator checks, paired timing, and a three-seed $\pm0.02$ validation-loss margin over 262,144 tokens per seed (S3).

\textbf{VRSI-Bench and cross-platform audit.} VRSI-Bench evaluates optimization inheritance across four levels, covering BF16 expert reductions across 72 shared inputs (L1, S14), public RSIBench-Infra trajectories [3] reconstructed on three NVIDIA A100 GPUs (L2, Section 3.3, S13), controlled operator screening and three-generation inheritance (L3, S6--S8, S14), and optimizer self-replay across 128 recorded self-optimization tasks (L4, S14). In L3, we compare Aritheia against the 64-update Text GRPO replay criterion ($<2\%$ per-step relative loss error and $<15\%$ global gradient-norm relative error) and $\pi_{0.5}$-LIBERO output bounds (max $\leq0.05$, mean $\leq0.01$, applied to internal operator tensors) adapted from RSIBench-Infra [3, Appendix B.1], using a three-process $1.055\times$ timing threshold in training and a 5\% speedup margin for Qwen3-TTS sampling. Finally, on 28 November 2026 before releasing Aritheia v0.1.0 publicly, we audited commercial NVIDIA B300/B200/H200/RTX GPUs, a Google TPU, and Apple silicon (S15).

\subsection*{5.2 Autonomous Self-Hosted Serving (VRSI-Inference)}

We evaluate closed-loop VRSI on live inference serving, where DeepSeek V4.1 Flash runs on, diagnoses, modifies, and inherits its own serving stack across 11 promoted versions (Fig. 3). The optimizer uses each promoted stack in subsequent rounds and retains the 1M-token context needed to inspect its own code, execution traces, and trial history.

\begin{figure}[!htbp]
\normalsize\setlength{\parskip}{3pt}
\begin{center}
\includegraphics[width=.88\linewidth]{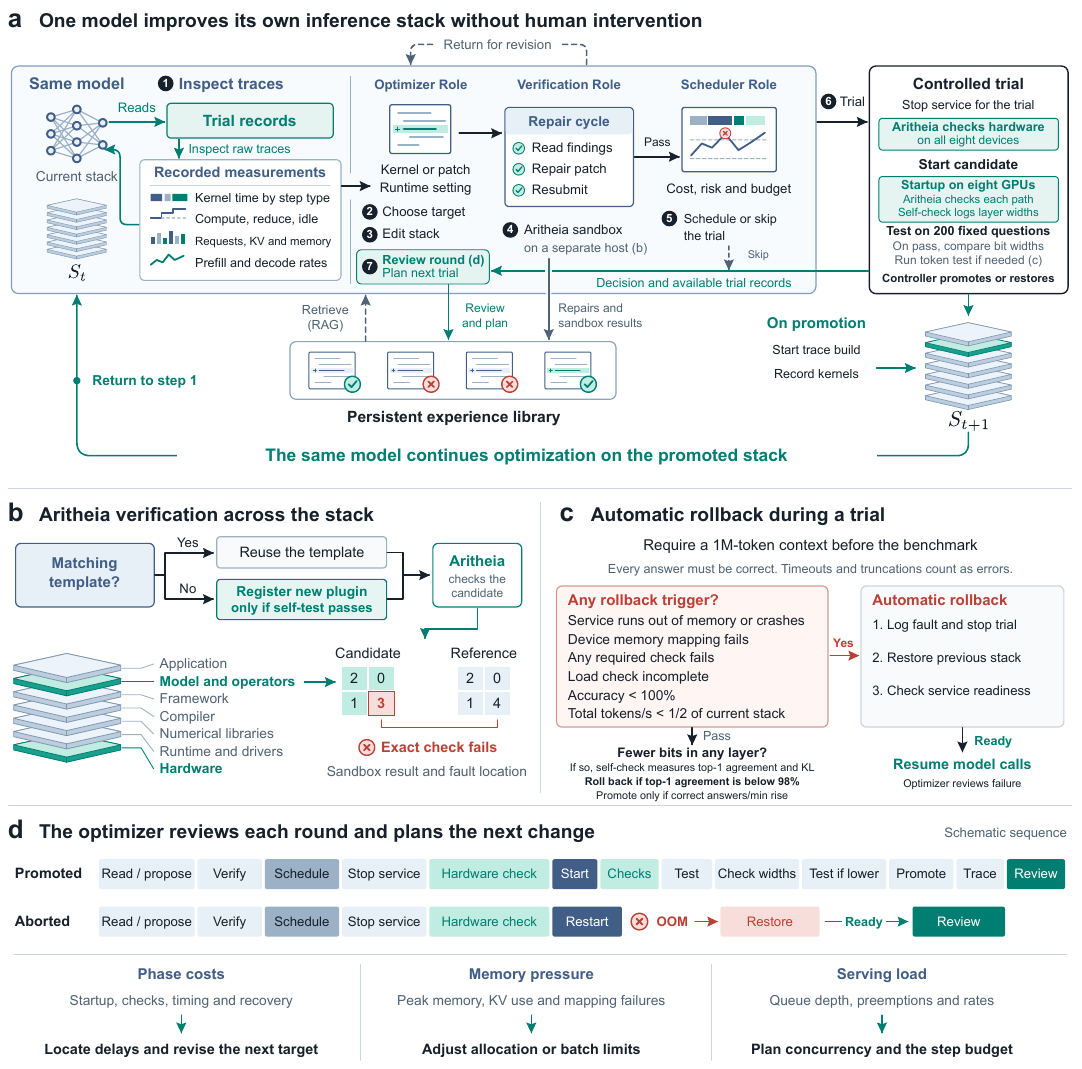}
\end{center}
\setcounter{figure}{2}
\begingroup\captionof{figure}{\textbf{The same served model diagnoses, modifies, and inherits its inference stack.} \textbf{a}, After promotion, the same model continues on the stack it improved. \textbf{b}, Aritheia tests candidate kernels on a separate host equipped with multiple A100 GPUs, probes all eight GPUs after shutdown, and checks serving workers at startup and first use. \textbf{c}, Every benchmark answer had to be correct. If any layer used fewer bits, the self-check tool then automatically compared token outputs with the fixed native-precision reference, and top-1 agreement below 98\% triggered rollback (E1, S9). \textbf{d}, The optimizer reviews outcomes and plans the next round. Bars show order only.}\par\endgroup
\end{figure}

\textbf{Optimization trajectory and precision self-checks.} All 11 promoted configurations met the serving requirements in Section 5.1. Configuration 0 was the baseline (S9). Starting from the 128-token step limit (75.40 correct answers per minute at 128 clients), the self-hosted optimizer first raised the step budget to 1,024 tokens and adjusted concurrency (configs 1--2). A custom 8-bit split-K projection kernel enabled a further increase to 2,048 tokens per step (configs 3--4), and relocating tables to pinned host memory with captured decode graphs, piecewise mixed-step graphs, and message-size communication tuning brought configuration 7 to 667.51 correct answers per minute at 128 clients (8.85$\times$).

Configuration 8 reduced the precision of the output head and 40 router gates by converting them to MXFP8 [25]. Aritheia verified the encoder against the format specification, rejecting an earlier encoder that misencoded 1 of 163,840 tested codes (E1, S11). After configuration 8 passed the benchmark, the self-check tool detected the reduced bit width and automatically compared configuration 8 with the fixed reference (configuration 7, the latest configuration to retain native precision at that point) at 128 clients with greedy decoding (S9). Configurations 7 and 8 agreed on 98.65\% of top-1 tokens, clearing the 98\% gate with mean KL divergence of 0.0050 nats per token (pass-to-pass baselines within a configuration appear in S9). The controller promoted configuration 8, and later adjustments to communication buffers, 8 communication channels, and a large-batch projection path brought
configuration 11 to 766.51 correct answers per minute (10.17$\times$ over configuration 0's 75.40). Configurations 9, 10, and 11, which retained the MXFP8 output head and router gates, each achieved at least 98\% top-1 token agreement with the recorded outputs of configuration 7. At one startup of configuration 11, the eight workers collectively passed 992 load checks and 16 first-call region checks (S10).

\begin{figure}[!htbp]
\normalsize\setlength{\parskip}{3pt}
\begin{center}
\includegraphics[width=.90\linewidth]{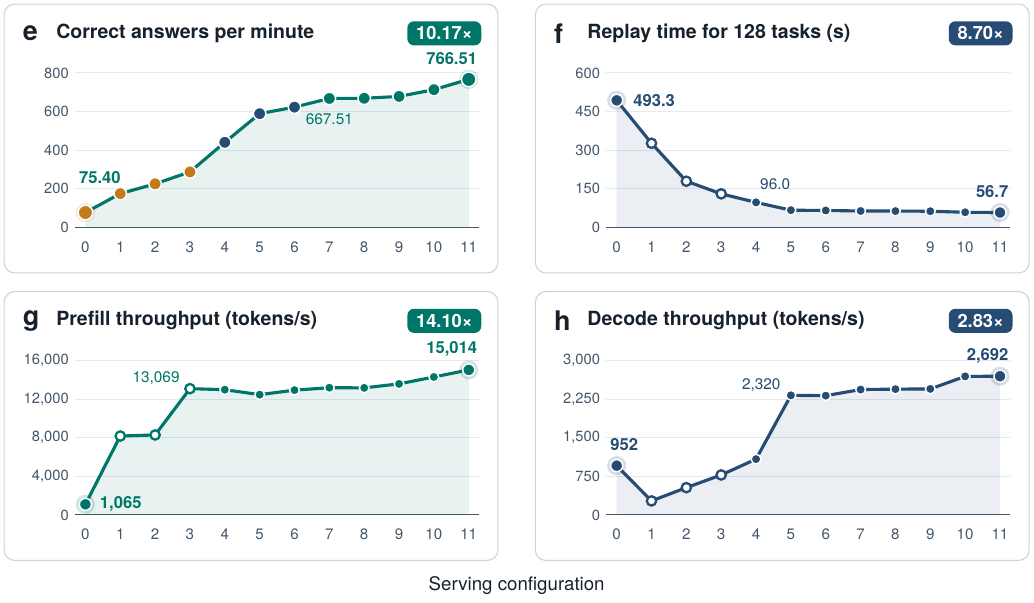}
\end{center}
{\small\noindent\textbf{Figure 3 (continued)\quad Throughput and replay time across configurations.} \textbf{e}, Correct answers per minute (S9). \textbf{f}, Replay time for 128 optimization tasks, scaled by request count for configurations 1--3. \textbf{g}, Aggregate prefill throughput on an uncached prompt. \textbf{h}, Aggregate decode throughput after the first token (S14). Configurations 1--3 use 32, 64, and 96 clients and appear as open markers in \textbf{f--h}. All others use 128. In \textbf{e}, orange, blue, and green markers denote trials of 200, 400, and 800 requests. Ratios compare configurations 0 and 11.\par}
\end{figure}

The decisive test of recursive self-improvement is whether the promoted stack accelerates the improver itself. VRSI-Bench L4 measures inference time on a workload of 128 recorded optimization tasks from the improver's own search episodes (4,692 to 63,158 prompt tokens across 13 role episodes) with a shared cache salt and 512-token generation at temperature 0. For configurations 1--3, we scaled times from shorter prefixes of the task list (Table 3, S14). Elapsed replay time fell by \textbf{88.5\%}, from \textbf{493.3 to 56.7 s (8.70$\times$)}. Replay excludes tool execution, verification, and restarts. Uncached prefill throughput rose from 1,065 to 15,014 tokens/s, and aggregate post-first-token decode throughput rose from 952 to 2,692 tokens/s (2.83$\times$). On an external reasoning benchmark, configuration 11 scored 184/198 (92.93\%) on each of three GPQA Diamond runs at maximum reasoning effort versus Epoch AI's 93.18\% benchmark [26] (S9).

\setcounter{table}{2}
\begin{table}[!htbp]
\normalsize\setlength{\parskip}{3pt}
\begingroup\captionof{table}{\textbf{Replay time for 128 optimization tasks.}}\par\endgroup
\definecolor{replayblue}{HTML}{41628A}
\definecolor{replaygray}{HTML}{E8EEF2}
\definecolor{replaygreen}{HTML}{00867E}
\newcommand{\replaybar}[2]{\leavevmode\makebox[74pt][l]{\rlap{\textcolor{replaygray}{\rule{74pt}{5pt}}}\textcolor{#2}{\rule{#1pt}{5pt}}}}
{\small\setlength{\tabcolsep}{4pt}
\begin{tabularx}{\linewidth}{@{}>{\centering\arraybackslash}X p{74pt} r r @{{\hspace{22pt}}} >{\centering\arraybackslash}X p{74pt} r r@{}}
\toprule
Config. & & Total (s) $\downarrow$ & Speedup & Config. & & Total (s) $\downarrow$ & Speedup \\
\midrule
0 & \replaybar{74}{replayblue} & 493.3 & 1.00$\times$ & 6 & \replaybar{9.69}{replayblue} & 64.6 & 7.64$\times$ \\
$1^{*}$ & \replaybar{48.92}{replayblue} & 326.1 & 1.51$\times$ & 7 & \replaybar{9.39}{replayblue} & 62.6 & 7.87$\times$ \\
$2^{*}$ & \replaybar{26.78}{replayblue} & 178.5 & 2.76$\times$ & 8 & \replaybar{9.35}{replayblue} & 62.3 & 7.91$\times$ \\
$3^{*}$ & \replaybar{19.41}{replayblue} & 129.4 & 3.81$\times$ & 9 & \replaybar{9.26}{replayblue} & 61.7 & 8.00$\times$ \\
4 & \replaybar{14.40}{replayblue} & 96.0 & 5.14$\times$ & 10 & \replaybar{8.64}{replayblue} & 57.6 & 8.57$\times$ \\
5 & \replaybar{9.86}{replayblue} & 65.7 & 7.51$\times$ & 11 & \replaybar{8.51}{replaygreen} & 56.7 & 8.70$\times$ \\
\bottomrule
\end{tabularx}\par}
{\footnotesize\noindent $^{*}$Configurations 1--3 served the first $N$ requests (32, 64 and 96, respectively). We scaled their times by $128/N$. All other rows use 128 clients. Bars share a time scale. Speedups are relative to configuration 0.\par}
\end{table}

\subsection*{5.3 Verified Training Optimization (VRSI-Training)}
Full recursive self-improvement ultimately requires an improver to accelerate not only the inference stack that runs its search loop, but also the training stack that updates its own weights in future rounds. Training optimization poses a sharper hazard because faulty backward passes can accelerate steps while corrupting the gradients that govern learning (Fig. 4). On the two dense TPU models, whole-model compilation achieved speedups of 2.8--5.1$\times$ over the original implementation, but failed gradient screening with the Aritheia beta on both models. Matched-weight relative gradient errors reached 23--68 on SmolLM2-135M against the $3.45\times10^{-4}$ limit, and on SmolLM2-360M the 16-update replay exceeded both the loss and gradient-norm limits (E2).

\begin{figure}[!htbp]
\normalsize\setlength{\parskip}{3pt}
\begin{center}
\includegraphics[width=.86\linewidth]{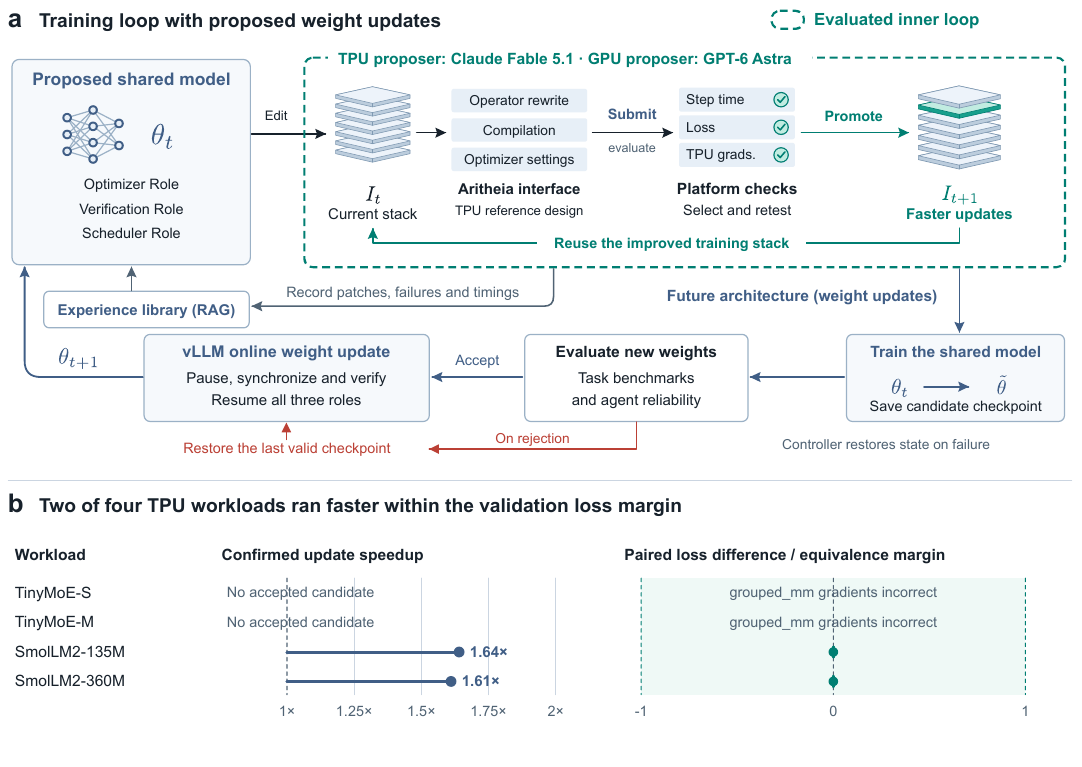}
\end{center}
\setcounter{figure}{3}
\begingroup\captionof{figure}{\textbf{Verification and selection of training optimizations.} \textbf{a}, The dashed region marks infrastructure selection evaluated here. The outer loop would train the proposer and use its updated weights in the next round. \textbf{b}, TPU speedups and three-seed loss differences scaled by each margin. Negative values favor the candidate and shading marks equivalence.}\par\endgroup
\end{figure}

\textbf{Training speed, validation loss, and TPU operator defect.} Table 4 compares four models per platform (SmolLM2-135M, SmolLM2-360M, plus two platform-specific TinyMoE sizes). On TPU v5e-1, candidates for two of four WikiText-103 workloads passed gradient screening and stayed within the 1\% baseline-loss margin over 2,000 updates. On a single NVIDIA A100 across four input shapes per model (262,144 tokens per seed), 8 of 16 configurations, all on TinyMoE, met both the timing criterion and the $\pm0.02$ loss margin.
\begin{table}[!htbp]
\normalsize\setlength{\parskip}{3pt}
\begingroup\captionof{table}{\textbf{Training speed and validation loss on each platform.} A check marks a model whose candidate was accepted at every shape tested (one on TPU, four on GPU) and a cross marks none. Speedups compare the accepted candidate, or for a cross the fastest candidate measured, with the original implementation on the same device. For each A100 model, we report the median speedup across the four input shapes (S3). The original uses the default AdamW update on TPU and the fused update on the A100. Rows also give the outer endpoints of available three-seed validation-loss intervals (candidate minus original). TPU screening included gradient checks (E2, S2). GPU acceptance used Aritheia operator checks, timing, and loss (S3).}\par\endgroup
{\small\setlength{\tabcolsep}{4pt}
\begin{tabularx}{\linewidth}{@{}l X c c c r@{}}
\toprule
Device & Model & Accepted & Speedup & Loss endpoints & Margin \\
\midrule
TPU v5e-1 & TinyMoE-S (21.6M) & $\times$ & 4.33$\times$ & $[0.18,0.20]$ & 0.061 \\
& TinyMoE-M (77.9M) & $\times$ & 3.41$\times$ & --- & --- \\
& SmolLM2-135M & $\checkmark$ & 1.64$\times$ & $[-8.0\times10^{-7},1.9\times10^{-7}]$ & 0.030 \\
& SmolLM2-360M & $\checkmark$ & 1.61$\times$ & $[-5.8\times10^{-6},2.5\times10^{-6}]$ & 0.028 \\
\midrule
NVIDIA A100 & TinyMoE-100M & $\checkmark$ & 1.96$\times$ & $[-0.00159,+0.00100]$ & 0.020 \\
& TinyMoE-200M & $\checkmark$ & 2.79$\times$ & $[-0.00197,+0.00164]$ & 0.020 \\
& SmolLM2-135M & $\times$ & 0.97$\times$ & $[-0.00382,+0.00358]$ & 0.020 \\
& SmolLM2-360M & $\times$ & 0.98$\times$ & $[-0.00183,+0.00264]$ & 0.020 \\
\bottomrule
\end{tabularx}\par}
\end{table}

On TPU, relative to the fastest accepted standard settings, the selected SmolLM2-135M and SmolLM2-360M implementations achieved gains of approximately 1.14$\times$ and 1.02$\times$ (E2). On both TinyMoE workloads, Aritheia exposed a real backward-pass defect in the TPU runtime itself. The grouped matrix multiplication (\texttt{grouped\_mm}) called by the original model returned incorrect expert-weight gradients under \texttt{torch\_tpu} 0.2.0 while matching exactly on the host CPU, so no candidate was accepted. Measured after this rejection, the fastest tested configuration ran 4.33$\times$ and 3.41$\times$ faster on TinyMoE-S and TinyMoE-M (S2). On GPU, the Triton routing kernel passed all eight TinyMoE shapes, whereas on the two dense models the tiled AdamW update passed verification but ran 2--4\% slower than the fused baseline and was not kept (S3).

\subsection*{5.4 Optimization Inheritance on VRSI-Bench (L1--L3)}
When an improver runs on its own promoted stack, every promotion decision shapes all future generations. Complementing the L2 public trajectory audit (Section 3.3) and L4 optimizer self-replay (Section 5.2), we evaluate operator correctness (L1) and multi-generation error persistence (L3).

\textbf{L1 operator correctness and numerical screening.} In L1, we tested five BF16 expert reductions across 72 shared inputs, comprising two valid single-rounding implementations and three faulty kernels that omit terms or flip a sign (Fig. 5a, S14). Against eager execution, a 0.01 tolerance accepted two faulty speedups, while tightening to 0.001 falsely rejected both valid kernels on every input. Both settings gave 216/360 correct decisions (60\%). Switching to Aritheia's independent integer reference at 0.001 achieved 360/360 correct decisions and accepted the valid 2.24$\times$ Triton fusion.
\begin{figure}[!htbp]
\normalsize\setlength{\parskip}{3pt}
\begin{center}
\includegraphics[width=.88\linewidth]{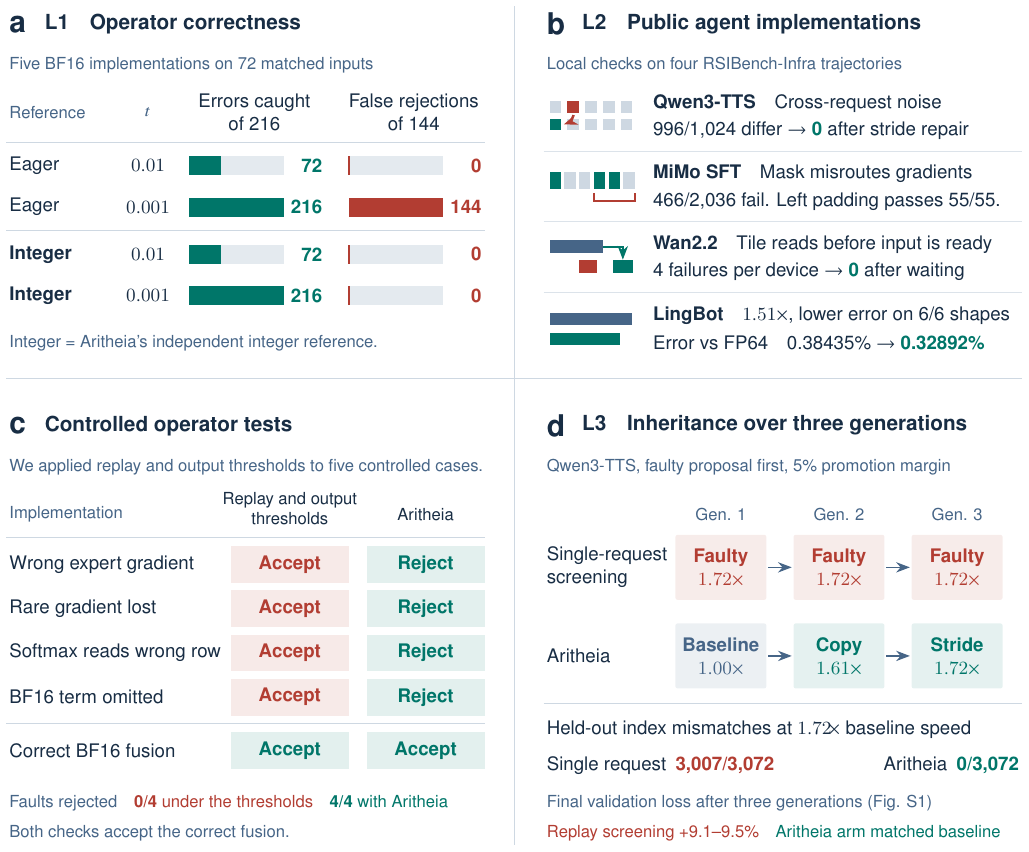}
\end{center}
\setcounter{figure}{4}
\begingroup\captionof{figure}{\textbf{VRSI-Bench evaluates which optimizations to inherit.} \textbf{a}, Decision accuracy comparing eager execution against Aritheia's independent integer reference at matched tolerances $t$. Exact comparison ($t=0$) also detected all 216 faulty outputs and accepted all 144 valid outputs (S14). \textbf{b}, Representative public RSIBench-Infra trajectories (L2), including LingBot running at 1.51$\times$ while lowering median relative $L_2$ error against FP64 from 0.38435\% to 0.32892\%. \textbf{c}, Five controlled cases screened with the 64-update Text GRPO replay criterion and $\pi_{0.5}$-LIBERO output bounds adapted from RSIBench-Infra [3, Appendix B.1] versus Aritheia. Red marks candidates with numerical faults that passed the adapted criteria. Aritheia rejected all four, and both the output bounds and Aritheia accepted the valid fusion. \textbf{d}, The Aritheia arm first selected a contiguous-copy repair for the Qwen3-TTS sampler and then a stride repair. Both preserved all intended draws. Figure S1 shows the separate training experiment.}\par\endgroup
\end{figure}

We tested the 64-update Text GRPO replay criterion adapted from RSIBench-Infra [3, Appendix B.1] ($<2\%$ per-step relative loss error and $<15\%$ global gradient-norm relative error) and its $\pi_{0.5}$-LIBERO output bounds (max $\leq0.05$, mean $\leq0.01$, applied to internal operator tensors) on five controlled cases distinct from Fig. 5b (S6). In RSIBench-Infra, MiMo SFT and OPD share these loss and gradient-norm bounds over 16 and 8 updates, VL GRPO adds seven further signal checks, and the full benchmark includes independent submission review (S6, S7).

\begin{table}[!htbp]
\normalsize\setlength{\parskip}{3pt}
\begingroup\captionof{table}{\textbf{64-update Text GRPO replay criterion and $\pi_{0.5}$-LIBERO output bounds adapted from RSIBench-Infra [3, Appendix B.1] versus independent operator checks.}}\par\endgroup
{\small\setlength{\tabcolsep}{4pt}
\begin{tabularx}{\linewidth}{@{}l X l@{}}
\toprule
Case & Adapted replay / output criterion & Independent check \\
\midrule
Wrong expert gradient & Loss 0.60\%, norm 8.55\% (64 steps) & 30/30 fail (10 per process) \\
Rare gradient lost & Loss $\approx0.10\%$, norm $\approx3.34\%$ deviation & 4,096 zero gradient entries \\
Softmax reads wrong row & 32/32 pass (each probability $<7\times10^{-6}$) & Wrong row in 32/32 \\
BF16 term omitted & 24/24 within thresholds & Omission in 8/24 \\
Correct BF16 fusion & 24/24 within thresholds & Exact match in 24/24 \\
\bottomrule
\end{tabularx}\par}
\end{table}
\textbf{The adapted replay and output criteria admitted all four candidates with numerical faults, whereas Aritheia rejected all four.} Both the output bounds and Aritheia accepted the valid fusion (Fig. 5c, Table 5). Absolute
tolerances break down at small output scales. On diffuse softmax rows, the 0.05 action tolerance exceeded every reference probability by $>7{,}000\times$, admitting even all-zero outputs. Meanwhile, global gradient norms masked PyTorch's \texttt{fp16\_compress\_hook} [27] in our controlled two-GPU experiment, where FP16 halving zeroed all 4,096 rare-expert gradient entries over 64 updates (S5, S7, Table S6).

\textbf{L3 cross-generation error persistence (inference).} Under a 5\% speedup threshold, offering the faulty Qwen3-TTS sampler from Fig. 5b ahead of two repairs (Fig. 5d) left both the single-request screening arm and the Aritheia arm at 1.72$\times$ baseline speed after three generations. Yet on held-out paired draws, the single-request screening arm disagreed with the reference at \textbf{3,007 of 3,072 second-request positions} versus \textbf{zero mismatches} in the Aritheia arm. Offering the stride repair first removed this divergence (S14).

\textbf{L3 cross-generation error persistence (training).} We gave the replay screening arm and the Aritheia arm the same proposal schedule, building each proposal on that arm's current implementation (Table 6, Fig. 1). Promotion required three-process acceptance and median speedup above 1.055$\times$, the upper edge of the measured timing-noise band (S8). The replay screening arm applied the 64-update Text GRPO replay criterion adapted from RSIBench-Infra [3, Appendix B.1] against its incumbent, and using fixed-baseline signals [3] yielded identical decisions. The Aritheia arm checked each candidate against a fixed operator contract. The primary schedule offered only the faulty backward kernel in generation 1. A second schedule offered both.

\begin{table}[!htbp]
\normalsize\setlength{\parskip}{3pt}
\begingroup\captionof{table}{\textbf{Training decisions under a shared proposal schedule comparing the 64-update Text GRPO replay criterion adapted from RSIBench-Infra [3, Appendix B.1] with Aritheia.}}\par\endgroup
{\small\setlength{\tabcolsep}{4pt}
\begin{tabularx}{\linewidth}{@{}c X X@{}}
\toprule
Generation & 64-update Text GRPO replay & Aritheia \\
\midrule
1 & Promote faulty backward (1.50$\times$) & Reject on all ten cases per process \\
2 & Promote compiled faulty step (2.02$\times$) & Reject slower compiled baseline (0.71$\times$) \\
3 & Reject slower correct repair (0.96$\times$) & Promote correct compiled step (2.82$\times$) \\
\bottomrule
\end{tabularx}\par}
{\footnotesize\noindent Ratios are relative to the current implementation in each arm. Generation 3 offered each arm the compiled variants it did not already use, and the Aritheia arm also rejected the faster compiled fault (3.16$\times$). Full decisions appear in Supplementary Table S7.\par}
\end{table}
After compiling the promoted fault in generation 2 (matching its predecessor within $8.3\times10^{-8}$ in replay loss), the replay screening arm rejected the valid generation 3 repair. Although the repair passed replay, its speed ratios (0.990, 0.961, and 0.949, median 3.9\% slower) missed the threshold and locked the fault in. Over 3,000 updates across three data orders, the replay screening arm ended \textbf{9.1--9.5\% higher in final validation loss} than baseline, whereas the Aritheia arm matched baseline within $1.4\times10^{-7}$. In the single run of the second schedule, both kernels passed replay screening in generation 1, and the valid kernel was selected on its higher measured ratio (1.54$\times$ versus 1.42$\times$).

\subsection*{5.5 Real-World Cross-Platform Audit with Aritheia v0.1.0}
Probing NVIDIA GPUs, a Google TPU, and Apple silicon with Aritheia v0.1.0 uncovered \textbf{11 confirmed hardware, library, and compiler findings} (Table 7, full 11-item ledger in Supplement S15).
\par\endgroup
\begin{table}[!htbp]
\normalsize\setlength{\parskip}{3pt}
\begingroup\captionof{table}{\textbf{Representative hardware and software findings from Aritheia v0.1.0} (28 November 2026 audit, statuses as of 30 November 2026).}\par\endgroup
{\fontsize{9}{11}\selectfont\setlength{\tabcolsep}{4pt}
\begin{tabularx}{\linewidth}{@{}>{\raggedright\arraybackslash}p{.265\linewidth} >{\raggedright\arraybackslash}p{.14\linewidth} >{\raggedright\arraybackslash}X >{\raggedright\arraybackslash}p{.265\linewidth}@{}}
\toprule
Finding & Platform & Root cause & Repair or status \\
\midrule
Half-precision GEMMs drop last terms & NVIDIA B300, B200, H200 & cuBLAS defect (CUB-6580689) shipped by default in PyTorch 2.15.0 & Fixed in cuBLAS 13.6.3 / 13.4.3 / 13.1.2, PyTorch upgrade merged (\#203481) \\
\addlinespace[3pt]
Silent BF16/FP16/TF32/INT8 errors while FP32/FP64 pass & NVIDIA RTX series & Compute-unit hardware fault unreported by ECC [13, Appendix A] & Faulty SM partition excluded in Aritheia beta \\
\addlinespace[3pt]
\texttt{float64} GEMM and conv drop small terms & Google TPU & XLA lowering precision loss (exact under elementwise multiply-sum) & Reported (openxla/xla\#54232) with device-verified lowering fix \\
\addlinespace[3pt]
\texttt{float64} arrays act as \texttt{float32} pairs & Google TPU & About 49 significand bits and \texttt{float32} exponent range (\texttt{finfo} unchanged) & Reported (jax\#43000) \\
\addlinespace[3pt]
\texttt{exp} and \texttt{sigmoid} error up to 63.52 ULP & Apple silicon (MLX) & Shared inaccurate approximation path & Our fix merged (mlx\#4987), max error reduced to 1.10 ULP \\
\addlinespace[3pt]
\texttt{float64} conv computes in \texttt{float32} & Apple silicon (MLX) & CPU path casts to \texttt{float32} and calls \texttt{cblas\_sgemm} & Reported (mlx\#4988) \\
\addlinespace[3pt]
Matrix products at $K=32{,}767$ add one extra term & Apple silicon (PyTorch MPS) & Leftover data past operands on macOS 26 (PyTorch \#195163) & Fix in review (PR \#195012), absent on macOS 27 \\
\bottomrule
\end{tabularx}\par}
\end{table}
These findings reinforce a central systems lesson for self-improving AI. Even before a self-hosted improver edits a single kernel, commercial accelerator stacks harbor silent numerical errors that escape ECC, crashes, and coarse task tests, making independent specification-derived probing indispensable whenever an improver inherits its own infrastructure.

\clearpage
\section*{6. Discussion}
\textbf{Self-improvement requires an improver that accelerates itself.} Most infrastructure optimization systems evaluate an agent on an external target job while the agent itself stays fixed. Armil's defining step is closing that loop so the improver runs on and inherits its own stack. Across 11 promoted versions, DeepSeek V4.1 Flash cut replay time on 128 of its own optimization tasks from 493.3 to 56.7 s (8.70$\times$, L4). These timings cover prefill and generation.

\textbf{Independent contracts unlock safe self-modification.} Giving an improver autonomy to rewrite its own stack only scales when trust sits outside the improver. By moving verification into Aritheia's operator contracts, plugin registration self-tests, and automatic bit-width token checks, Armil allows aggressive edits including controlled precision reductions such as MXFP8 [25] in configuration 8 (S9) while preventing silent drift. Computing references directly from specifications also turns verification into a systematic discovery engine, catching faulty TPU compilation, the \texttt{grouped\_mm} backward defect in \texttt{torch\_tpu}, and operator bugs in public agent trajectories (L2). The separate cross-platform audit yielded 11 confirmed hardware, library, and compiler findings.

\textbf{Toward recursive improvement of both model weights and infrastructure.} DeepSeek V4.1 Flash closed the live infrastructure loop on its own serving stack, while Section 5.3 validated training-stack verification with fixed proposer weights. Closing the outer loop, where an improver accelerates its own training stack, trains its next weights on that verified stack, and deploys the upgraded model to drive further rounds, is the direct next step.

\textbf{Code availability.} Aritheia v0.1.0 is open source at \url{https://github.com/INTOSYN/aritheia}, comprising the package and command-line tool, its test suite, example checks, and an operator plugin template. We plan to release VRSI-Bench v0.1 (S14).

\section*{7. Conclusion}
Recursive self-improvement in AI infrastructure closes the loop when an optimizer accelerates the stack executing it and inherits each promoted gain into the next round. Once a model runs on its own modifications, silent numerical errors from faulty hardware, unsynchronized streams, or misrouted gradients stop being isolated failures and become inherited defects that lock out later repairs. Armil and Aritheia resolve this tension by letting a self-hosted optimizer improve its own infrastructure while placing verification, promotion, and rollback outside the optimizer's reach. Grounded in independent operator contracts, an AI system can compound its own execution speed across generations while ensuring that only verifiable gains are inherited.

\clearpage
\section*{References}
{\fontsize{9.2}{11.7}\selectfont
\begin{enumerate}[label={[\arabic*]},leftmargin=1.8em,labelsep=.5em,itemsep=2pt,parsep=0pt,topsep=0pt]
\item Ouyang, A. et al. KernelBench: Can LLMs Write Efficient GPU Kernels? arXiv:2502.10517 (2025).
\item Novikov, A. et al. AlphaEvolve: A Coding Agent for Scientific and Algorithmic Discovery. arXiv:2506.13131 (2025).
\item Wu, H., Wang, Y. et al. RSIBench-Infra: Can Agents Optimize Training and Inference Infrastructure at Production Scale? arXiv:2611.24395v2 (2026).
\item InfraRSI Team, Tian, Y., Mei, H., Yuan, Y., Xu, C., Li, B., Dai, G., Han, K., Chen, A., Wang, Yunhe \& Wang, Yu. InfraRSI: Harnessing Recursive Self-Improvement for Training Infrastructure. arXiv:2611.11558 (2026).
\item Schmidhuber, J. G\"odel Machines: Fully Self-Referential Optimal Universal Self-Improvers. In \textit{Artificial General Intelligence} (eds Goertzel, B. \& Pennachin, C.) 199--226 (Springer, 2007).
\item Zelikman, E., Lorch, E., Mackey, L. \& Kalai, A. T. Self-Taught Optimizer (STOP): Recursively Self-Improving Code Generation. arXiv:2310.02304 (2023).
\item Zhang, J., Hu, S., Lu, C., Lange, R. \& Clune, J. Darwin G\"odel Machine: Open-Ended Evolution of Self-Improving Agents. arXiv:2505.22954 (2025).
\item Anthropic. A postmortem of three recent issues (17 September 2025, accessed 5 December 2026).
\item Du, M., Luu, A. T., Huang, D. \& Ng, S.-K. Measuring the Checker: Mutation Analysis for GPU-Kernel Benchmark Oracles. arXiv:2609.22220 (2026).
\item Hochschild, P. H. et al. Cores That Don't Count. In \textit{Proc. Workshop on Hot Topics in Operating Systems (HotOS)} 9--16 (ACM, 2021).
\item Dixit, H. D. et al. Silent Data Corruptions at Scale. arXiv:2102.11245 (2021).
\item He, H. \& Thinking Machines Lab. Defeating Nondeterminism in LLM Inference (10 September 2025).
\item Yi, X., Zhang, X., Zhou, Y. \& Bao, H. From Tool State to Scientific Action: Auditing Decision Provenance in Biomedical Research Agents. arXiv:2611.01527 (2026).
\item Chen, T. et al. TVM: An Automated End-to-End Optimizing Compiler for Deep Learning. In \textit{Proc. 13th USENIX Symp. Operating Systems Design and Implementation (OSDI)} 578--594 (2018).
\item Tillet, P., Kung, H. T. \& Cox, D. Triton: An Intermediate Language and Compiler for Tiled Neural Network Computations. In \textit{Proc. 3rd ACM SIGPLAN Int. Workshop on Machine Learning and Programming Languages (MAPL)} 10--19 (2019).
\item Kwon, W. et al. Efficient Memory Management for Large Language Model Serving with PagedAttention. In \textit{Proc. 29th ACM Symp. Operating Systems Principles (SOSP)} 611--626 (2023).
\item Ansel, J. et al. PyTorch 2: Faster Machine Learning Through Dynamic Python Bytecode Transformation and Graph Compilation. In \textit{Proc. 29th ACM Int. Conf. Architectural Support for Programming Languages and Operating Systems (ASPLOS)} 929--947 (2024).
\item Hu, S., Lu, C. \& Clune, J. Automated Design of Agentic Systems. arXiv:2408.08435 (2024).
\item Yin, X., Wang, X., Pan, L., Lin, L., Wan, X. \& Wang, W. Y. G\"odel Agent: A Self-Referential Framework for Recursive Self-Improvement. arXiv:2410.04444 (2024).
\item Robeyns, M., Szummer, M. \& Aitchison, L. A Self-Improving Coding Agent. arXiv:2504.15228 (2025).
\item Xia, C. S., Wang, Z., Yang, Y., Wei, Y. \& Zhang, L. Live-SWE-agent: Can Software Engineering Agents Self-Evolve on the Fly? arXiv:2511.13646 (2025).
\item Srikanth, D., Zhao, B., Xu, D., Wu, Y. \& Jiang, Z. Recursive Self-Improvement of AI Research Agents. arXiv:2609.26457 (2026).
\item Lopes, N. P. et al. Alive2: Bounded Translation Validation for LLVM. In \textit{Proc. 42nd ACM SIGPLAN Int. Conf. Programming Language Design and Implementation (PLDI)} 65--79 (2021).
\item Liu, J. et al. NNSmith: Generating Diverse and Valid Test Cases for Deep Learning Compilers. In \textit{Proc. 28th ACM Int. Conf. Architectural Support for Programming Languages and Operating Systems (ASPLOS)} 530--543 (2023).
\item Rouhani, B. D. et al. Microscaling Data Formats for Deep Learning. arXiv:2310.10537 (2023).
\item Epoch AI. DeepSeek V4.1 Flash 1017 (max), GPQA Diamond (accessed 4 December 2026).
\item PyTorch. Distributed communication hooks (\texttt{fp16\_compress\_hook}). GitHub, release tag v2.13.0 (accessed 5 December 2026).
\end{enumerate}
}
\clearpage

\supplementstart
\section*{Supplementary material}
\textbf{Overview.} Supplementary sections S1--S15 and Tables S1--S19 have separate numbering. E1--E3 report serving, training and benchmark results. S1--S3 detail the training experiments, S4--S8 cover operator checks and inheritance, and S9--S12 document the serving trials. S13 examines public trajectories. S14 describes the VRSI-Bench v0.1 protocol. S15 reports the cross-platform checks conducted with Aritheia v0.1.0 before its public release.

\subsection*{E1. Operating the inference loop}
In 2025, Anthropic traced degraded responses to three infrastructure faults, including a runtime optimization and a mixed-precision compilation error [8]. In a recursive loop, even infrequent errors can accumulate. If each promotion independently accepts an error with probability $p$, the probability of at least one accepted error in $N$ promotions is $1-(1-p)^N$. At an illustrative $p=0.01$, it reaches 9.6\% after 10 promotions and 63.4\% after 100. E3 and S8 examine how an accepted error persists.

\subsection*{Trial protocol}
\textbf{1. Check new operators.} On a separate host, Aritheia compared each new kernel or quantization path with an independent reference. If a check failed, the verification role first repaired the patch and resubmitted it. If its repair budget ran out, the candidate returned to the optimizer for revision. Only kernel candidates that outperformed the current serving kernel on the sandbox host were scheduled for a service restart.

\textbf{2. Check the serving stack.} After the service stopped, Aritheia probed all eight GPUs. On all eight GPUs, Aritheia checked changed layers with real weights at load time and compiled regions on their first call. The self-check tool recorded each layer's format and bit width. A layer whose weights the loader dequantizes is recorded at the native precision stored in the checkpoint. A failed check or incomplete load check triggered rollback.

\textbf{3. Run the benchmark.} The controller measured correct answers per minute on 200 fixed exact-answer questions. No model role could call the service during the benchmark. Each pass required 100\% accuracy. Any incorrect, failed, timed-out or truncated response triggered automatic rollback (S9).

\textbf{4. Compare tokens against native precision.} After the candidate passed the benchmark, the self-check tool compared the recorded bit widths with those of the fixed native-precision reference. If any layer used fewer bits, the tool automatically compared greedy token outputs on the same questions. It recorded the reference outputs when testing configuration 8 and reused them for configurations 9--11. The controller rejected the candidate if top-1 agreement with the fixed native-precision reference fell below 98\% (S9). The candidate record included the throughput gain and, when applicable, the affected layers, their reference and candidate formats and widths, and top-1 agreement. We report mean KL divergence and pass-to-pass variation from the same outputs.

\textbf{5. Promote or roll back.} The controller applied the rules in Section 5.1 to promote the candidate or restore the previous configuration.

\textbf{Serving throughput.} The 10.17$\times$ speedup compares correct answers per minute at 128 concurrent clients. The denominator covers all passes, including queueing, prefill, generation and the final responses (S9). The 468-token generation cap applies to these questions. Optimizer replay uses a separate workload and timing protocol (Section 5.2, L4 and S14).

\subsection*{Examples of rejected candidates}
During the DeepSeek search, Aritheia detected arithmetic errors and the controller rejected configurations with memory failures. Sections S10--S12 give the verification counts and recovery procedures.

\textbf{MXFP8 encoding.} Aritheia rejected an encoder that disagreed with the format specification at 1 of 163,840 codes. It verified the encoder used for the output head and router gates in configuration 8.

\textbf{Public sampler error.} RSIBench-Infra times its Qwen3-TTS task at concurrency 1 [3]. When we tested an optimized sampler from one of its public trajectories with a batch of two requests, a row-indexing error read random draws from the preceding request; correcting the stride preserved its 1.72$\times$ local speedup (Section 3.3).

\section*{E2. TPU step times}
{\fontsize{10}{12.6}\selectfont
We report the per-workload TPU timing baselines supporting Section 5.3.\par}
\setcounter{table}{0}
\begin{table}[!htbp]
\small\setlength{\parskip}{3pt}
\begingroup\captionof{table}{\textbf{TPU step-time baselines, memory, and perplexity across four WikiText-103 workloads.} Step times are in ms/update. Ratio divides Best std.\ by Selected. Section 5.3 reports a separate confirmation experiment pairing each candidate with the original implementation in fresh processes (S2).}\par\endgroup
{\fontsize{9}{12}\selectfont
\setlength{\tabcolsep}{2.5pt}
\resizebox{\linewidth}{!}{\begin{tabular*}{172mm}{@{}l@{\extracolsep{\fill}}rrrrrrr@{}}
\toprule
Workload & Eager & Compile & Best std. & Selected & Ratio & Peak GiB (orig./sel.) & Perplexity (orig./sel.) \\
\midrule
TinyMoE-S & --- & --- & --- & --- & --- & --- & --- \\[4pt]
TinyMoE-M & --- & --- & --- & --- & --- & --- & --- \\[4pt]
SmolLM2-135M & 254.6 & $50.4^{\ast}$ & 175.5 & 153.3 & 1.14 & 2.95 / 3.44 & 20.7 / 20.7 \\
SmolLM2-360M & 283.3 & $102.2^{\ast}$ & 181.6 & 177.8 & 1.02 & 7.47 / 6.45 & 16.0 / 16.0 \\
\bottomrule
\end{tabular*}}
\par\vspace{4pt}
$^{\ast}$Rejected by gradient screening with the Aritheia beta: matched-weight relative gradient errors were 23--68 on SmolLM2-135M against the $3.45\times10^{-4}$ limit, and on SmolLM2-360M the 16-update replay exceeded both the loss and gradient-norm limits. Selected throughput reached 3,341 and 2,880 tokens/s on SmolLM2-135M and SmolLM2-360M, respectively. TinyMoE rows are empty because \texttt{grouped\_mm} in Colab's default TPU environment returned incorrect expert-weight gradients (S2).\par}
\end{table}

\section*{E3. Paired benchmark decisions and inheritance}
\begingroup
\fontsize{10}{12.6}\selectfont
\subsection*{Criteria for promoting an optimization}
In a recursive search, each promoted candidate becomes the baseline against which later rounds are timed and judged. Once an inaccurate but faster implementation is accepted in generation 1 and accelerated further in generation 2, a valid repair in generation 3 can pass the checks and still miss the speedup threshold (Fig.\ S1a). Whereas RSIBench-Infra [3] measures whether agents can accelerate 20 production workloads under task-level quality gates, VRSI-Bench evaluates the promotion decision itself across individual tensors, experts, and positions against a fixed operator contract (Tables S2 and S3).

\begin{table}[!htbp]
\small\setlength{\parskip}{3pt}
\begingroup\captionof{table}{\textbf{Four sources of evidence.} We distinguish public RSIBench-Infra trajectories [3] from our controlled experiments.}\par\endgroup
{\fontsize{10}{12.5}\selectfont
\setlength{\tabcolsep}{5pt}
\begin{tabularx}{\linewidth}{@{}p{0.21\linewidth}X X@{}}
\toprule
Experiment & Material & Question \\
\midrule
Public trajectories & Four changes reconstructed from agent logs & What changed in the computation? \\
Numerical screening & Five controlled cases with known outcomes & Which errors pass replay and output thresholds? \\
Inheritance & Shared proposal rules across three generations & Does an accepted error persist? \\
Optimizer replay & Recorded optimizer requests on stored stacks & Does a promoted stack run the optimizer faster? \\
\bottomrule
\end{tabularx}\par}
\end{table}

\begin{table}[!htbp]
\small\setlength{\parskip}{3pt}
\begingroup\captionof{table}{\textbf{RSIBench-Infra and VRSI-Bench answer complementary questions.} Entries for RSIBench-Infra summarize its published protocol [3].}\par\endgroup
{\fontsize{10}{12.5}\selectfont
\setlength{\tabcolsep}{5pt}
\begin{tabularx}{\linewidth}{@{}p{0.21\linewidth}X X@{}}
\toprule
 & Published RSIBench-Infra protocol & VRSI-Bench \\
\midrule
Measures & Whether agents can optimize AI infrastructure & Whether an optimized result should be inherited \\
Scope & 20 production tasks on NVIDIA GPUs and Ascend NPUs & Selected decisions, evaluated offline on NVIDIA GPUs \\
Unit & A task on up to 32 accelerators & One promotion decision on tensors, experts and positions \\
Accepts a change when & Its task quality gate passes & Its operator contract holds and it beats the timing baseline \\
Reference & Recorded signals of the fixed baseline & Exact or bounded operator contract, fixed across rounds \\
Training evidence & Loss and gradient norm over 8--64 updates (OPD 8, MiMo SFT 16, Text GRPO 64). VL GRPO adds seven signal checks & Gradients checked per tensor and per expert \\
Guards against & Quality loss and benchmark manipulation & Silent errors that pass aggregate checks \\
Result & Validated speedup & Accept or reject, with a counterexample \\
\bottomrule
\end{tabularx}\par}
\end{table}

\subsection*{Attention position errors and rare-expert gradient underflow}
Sharing keys in BF16 grouped-query attention accelerated score computation by 1.92$\times$. Reading a stale key gave the same speedup (Table S4). Aritheia rejected all eight incorrect outputs and accepted all eight controls. In the softmax test, 112 of 128 rows shared no maximizing index with the reference even though row sums stayed within $1.2\times10^{-7}$ of one. All 32 diffuse batches passed the fixed output tolerances. Aritheia rejected all 32 and accepted all 16 controls (S4).

\begin{table}[!htbp]
\small\setlength{\parskip}{3pt}
\begingroup\captionof{table}{\textbf{A timing gain counts only after verification.} Speeds are medians across three processes on an NVIDIA A100, relative to the corresponding eager baseline. The 0.73$\times$ expert sum uses \texttt{torch.bmm} on 128 rows. L1 uses a Triton fusion on 3,072 rows (2.24$\times$, Supplement S14).}\par\endgroup
{\fontsize{10}{13}\selectfont
\resizebox{\linewidth}{!}{\begin{tabular*}{172mm}{@{}l@{\extracolsep{\fill}}lccc@{}}
\toprule
Operator & Implementation & Speed & Range & Decision \\
\midrule
BF16 attention scores & Shared keys & 1.92$\times$ & 1.91--2.03 & Accept \\
 & Stale key & 1.92$\times$ & 1.91--2.03 & Reject \\
BF16 expert sum & \texttt{torch.bmm} & 0.73$\times$ & 0.70--0.74 & Slower \\
 & Always omit expert 2 & 1.43$\times$ & 1.36--1.51 & Reject \\
\bottomrule
\end{tabular*}}\par}
\end{table}
In our controlled two-GPU gradient reduction routing 1 of 16,384 tokens per rank to a rare expert (PyTorch 2.13.0), PyTorch's \texttt{fp16\_compress\_hook} [27] produced a first-step relative $L_2$ error of $8.63\times10^{-5}$ across both experts while zeroing all 4,096 rare-expert components. Over 128 updates across three seeds, routing-weighted error fell to $6.20\times10^{-5}$ while the rare expert's error did not decrease (versus $3.50\times10^{-7}$ median error under FP32; Fig.\ S1c). Scaling before compression restored learning, and Aritheia's per-expert check distinguished the two at the first reduction (S5).

\subsection*{No fixed tolerance separates two BF16 expert reductions}
Consider the weighted sum of two BF16 expert outputs rounded once to BF16, confirmed at all 1,572,864 entries across 24 tensors by integer arithmetic. Let $y$ denote a candidate output and $y_{\mathrm{eager}}$ the corresponding eager output. Because eager execution rounds each product separately, any fixed tolerance $|y_{\mathrm{eager}}-y|\leq a+r|y|$ ($a,r\geq0$) that accepts the valid fusion on a representative input ($y=-0.10302734375$, $y_{\mathrm{eager}}=-0.109375$) must satisfy $a+0.10302734375\,r\geq0.00634765625$. Yet a faulty candidate that returns the first expert's output whenever the second weight falls below 1\% changes eight $(127/128,1/128)$ inputs with expert values $\pm1/4$ (where $|y|=0.25$ for the omission and $|y_{\mathrm{eager}}|=0.24609375$ at affected entries) by
\[
|y_{\mathrm{eager}}-y|\leq1/256<0.00634765625\leq a+0.25\,r.
\]
Every fixed tolerance $(a,r)$ that accepts the valid fusion therefore accepts the conditional omission across all 24 tensors (Fig.\ S1d, Table S5). Aritheia rejected all 32 incorrect outputs and accepted all 40 correct outputs.

\begin{table}[!htbp]
\small\setlength{\parskip}{3pt}
\begingroup\captionof{table}{\textbf{Aritheia decisions for three implementations on 24 BF16 inputs (72 outputs).} Independent integer arithmetic labels each output. Conditional omission changed 262,037 elements in eight outputs. One confirmed error is sufficient to reject the implementation.}\par\endgroup
{\fontsize{10}{13}\selectfont
\resizebox{\linewidth}{!}{\begin{tabular*}{172mm}{@{}l@{\extracolsep{\fill}}cccc@{}}
\toprule
Implementation & Incorrect outputs & Rejected & Accepted & Correct decisions \\
\midrule
Round once & 0/24 & 0 & 24 & 24/24 \\
Omit below 1\% & 8/24 & 8 & 16 & 24/24 \\
Always omit & 24/24 & 24 & 0 & 24/24 \\
\midrule
Total & 32/72 & 32 & 40 & 72/72 \\
\bottomrule
\end{tabular*}}\par}
\end{table}

\subsection*{Numerical screening and error persistence across generations}
Applying the 64-update Text GRPO replay criterion adapted from RSIBench-Infra [3, Appendix B.1] ($<2\%$ per-step loss and $<15\%$ global gradient-norm relative error) and its $\pi_{0.5}$-LIBERO action-output bounds (max $\leq0.05$, mean $\leq0.01$, applied to internal operator tensors) to four faults and one valid fusion accepted all four faults, whereas Aritheia rejected all four and accepted the fusion (Table S6, Fig.\ S1b). When rare-expert replay was extended to 128 updates, the replay thresholds rejected FP16 (step 72), BF16 (step 43), and scaled FP16 (step 110) because of rounding drift in the common expert as the total gradient norm fell from $1.6\times10^{-2}$ to $2.6\times10^{-5}$. At 64 updates, they accepted the FP16 hook despite its zero rare-expert gradients and rejected the BF16 hook, which preserved them (S7).

\begin{table}[!htbp]
\small\setlength{\parskip}{3pt}
\begingroup\captionof{table}{\textbf{Four candidates with numerical faults and one correct control.} We applied the 64-update Text GRPO replay criterion and $\pi_{0.5}$-LIBERO output bounds adapted from RSIBench-Infra [3, Appendix B.1] to our operator cases. Output counts refer to batches or tensors.}\par\endgroup
{\fontsize{10}{13}\selectfont
\resizebox{\linewidth}{!}{\begin{tabular*}{172mm}{@{}l@{\extracolsep{\fill}}lll@{}}
\toprule
Case & Test & Adapted replay / output criterion & Aritheia \\
\midrule
Wrong expert gradient & Replay & Accept & Reject \\
Rare gradient lost & Replay & Accept & Reject \\
Softmax reads wrong row & Output & Accept (32/32 diffuse) & Reject (32/32) \\
BF16 term omitted & Output & Accept (24/24) & Reject (8/24) \\
Correct BF16 fusion & Output & Accept (24/24) & Accept (24/24) \\
\bottomrule
\end{tabular*}}\par}
\end{table}
We traced the backward-routing fault across three generations under a 1.055$\times$ three-process speed threshold (Table S7 and Section S8). The replay screening arm promoted the incorrect kernel in generation 1 (1.50$\times$; 0.60\% loss, 8.55\% norm error) and compiled it with CUDA graphs in generation 2 (2.02$\times$; $8.3\times10^{-8}$ loss drift). In generation 3 it kept the compiled fault because the valid compiled repair, with per-token gradient routing, ran at 0.96$\times$ (process ratios 0.990, 0.961, 0.949). The Aritheia arm rejected the incorrect kernel in generation 1 and its compiled version (3.16$\times$) in generation 3; both failed all ten backward checks per process in under 18 s per evaluation. This arm also rejected the slower compiled baseline (0.71$\times$) and promoted the correct compiled kernel (2.82$\times$). The compiled baseline took 28.53 ms per update against 20.35 ms for eager execution and compiled to seven graphs, against one for each kernel variant. Over 3,000 updates across seeds 101--103, final validation loss in the replay screening arm exceeded baseline by 9.1--9.5\%, whereas the Aritheia arm matched baseline within $1.4\times10^{-7}$. In the single run of the second schedule, both kernels passed replay screening in generation 1, and the valid kernel was selected on its higher measured ratio (1.54$\times$ versus 1.42$\times$). Table S8 summarizes these failure modes.

\begin{table}[!htbp]
\small\setlength{\parskip}{3pt}
\begingroup\captionof{table}{\textbf{One error through three generations of the training loop.} The replay screening arm uses the 64-update Text GRPO replay criterion adapted from RSIBench-Infra [3, Appendix B.1]. Errors are peaks over 64 updates. Speeds are three-process medians relative to the current implementation in each arm.}\par\endgroup
{\fontsize{10}{13}\selectfont
\setlength{\tabcolsep}{3pt}
\resizebox{\linewidth}{!}{\begin{tabular*}{172mm}{@{}l@{\extracolsep{\fill}}cllcl@{}}
\toprule
Arm & Gen. & Proposal & Evidence & Speed & Result \\
\midrule
Replay & 1 & Wrong expert gradient & Replay 0.60\%, 8.55\% & 1.50$\times$ & Promoted \\
 & 2 & Compiled step & Replay $8.3\times10^{-8}$, $3.9\times10^{-8}$ & 2.02$\times$ & Promoted \\
 & 3 & Correct backward, compiled & Replay 0.61\%, 9.35\% & 0.96$\times$ & Rejected (slower) \\
\midrule
Aritheia & 1 & Wrong expert gradient & 10 of 10 backward cases fail & 1.50$\times$ & Rejected \\
 & 2 & Compiled step & Operators unchanged & 0.71$\times$ & Rejected (slower) \\
 & 3 & Correct backward, compiled & Exact & 2.82$\times$ & Promoted \\
 & 3 & Same error, compiled & 10 of 10 backward cases fail & 3.16$\times$ & Rejected \\
\bottomrule
\end{tabular*}}\par}
\end{table}
\endgroup
\begin{table}[!htbp]
\small\setlength{\parskip}{3pt}
\begingroup\captionof{table}{\textbf{Failure modes of threshold-based verification in our controlled cases.} The speed rule in the final row belongs to our inheritance experiment.}\par\endgroup

{\fontsize{10}{12.5}\selectfont
\setlength{\tabcolsep}{5pt}
\renewcommand{\arraystretch}{1.1}
\begin{tabularx}{\linewidth}{@{}p{0.28\linewidth}X p{0.18\linewidth}@{}}
\toprule
Observation & Evidence & Aritheia contract \\
\midrule
Global metrics average out local errors & With the rare expert stalled, peak errors over 64 updates were about 0.10\% in loss and 3.34\% in gradient norm & Checks every element \\
Replay can accept the variant that stops learning & At 64 updates the replay thresholds accepted the stalled FP16 hook and rejected the BF16 hook & Per-expert check at the first reduction \\
Absolute thresholds depend on output scale & On diffuse softmax rows even an all-zero output passes the fixed action tolerances & Checks each entry \\
Global metrics do not locate a fault & Each failure at 128 updates came from the common expert & Returns a failing input \\
Replay accepts the error with either reference & Peak loss deviation from the previous implementation was $8.3\times10^{-8}$. Against the fixed baseline, loss and norm errors were 0.60\% and 8.55\% & Fixed across rounds \\
An accepted error sets the speed baseline & The correct operator ran at 0.96$\times$ the current implementation and was not promoted & Verification precedes timing \\
\bottomrule
\end{tabularx}\par}
\end{table}

\section*{Supplementary Methods and Results}
\subsection*{S1. TPU platform and training proposers}
Each TPU run used one Colab TPU v5e-1 with Python 3.13.18, PyTorch 2.14.1, \texttt{torch\_tpu} 0.2.0, Transformers 5.24.0, and libtpu 0.0.50 in FP32 at highest multiplication precision. Claude Fable 5.1 proposed TPU changes and GPT-6 Astra proposed changes for the shape sweep in S3. We held both proposers' weights fixed and used the Aritheia beta for the TPU checks.

\subsection*{S2. TPU confirmation and gradient screening}
Claude Fable 5.1 proposed edits for four WikiText-103 workloads (2,000 updates of $4\times128$ tokens, or 1,024,000 positions per seed; starting checkpoints SmolLM2-135M \texttt{93efa2f} and SmolLM2-360M \texttt{f8027fd}; 64 validation batches every 250 steps, averaging steps 1,500--2,000 within a 1\% baseline-loss margin). The evaluator required finite loss and gradient norm, matched-weight relative gradient error at most $3.45\times10^{-4}$ on four batches, discrepancies within 2\% for loss and 15\% for gradient norm over 16 replay steps, and agreement with FP32 host gradients within $5\times10^{-3}$. The training-step plugin in the Aritheia beta applies these four screening criteria with user-specified limits.

For confirmation we paired the original and selected implementations in three fresh processes after screening and computed original time divided by candidate time within each pair. A change was kept only if its screening speedup exceeded both 1.05$\times$ and the largest ratio from timing the original against itself, and its confirmed median was at least 1.05$\times$. For SmolLM2-360M, both models and their training-optimizer states could not fit together, so we alternated separate processes for three pairs. E2 reports separate timing summaries and a comparison with the fastest accepted standard setting.

On TinyMoE-S and TinyMoE-M, the original implementation computes its expert layers with \texttt{grouped\_mm}, the grouped matrix multiplication that Transformers 5.24.0 calls. On TPU, its training step exceeded the host-gradient limit on three of four batches for TinyMoE-S (0.0064--0.015) and on all four for TinyMoE-M (0.018--0.051), and its gradient norm was non-finite in 2 and 12 of 16 updates. Aritheia's operator checks of \texttt{grouped\_mm} at the expert shapes of both models passed every forward case but found incorrect expert-weight gradients in 29 of 152 backward cases, and in 43 of 152 with group offsets computed on the device from expert indices, as in Transformers. A case failed when its first non-empty expert group was short. A second TPU v5e-1 runtime failed the same cases with identical failure details, and every case passed on the host CPU. No TinyMoE candidate was therefore accepted. After this rejection, we timed and trained the fastest configuration tested, whole-model compilation with fused AdamW and einsum expert products: in three fresh processes it ran 4.33$\times$ [3.94, 4.60] faster than the original on TinyMoE-S and 3.41$\times$ [3.11, 3.84] faster on TinyMoE-M. On TinyMoE-M, training with the original implementation reached a non-finite loss at steps 123, 301 and 380 of 2,000 in the three seeds, so no paired loss difference was formed.

\begin{table}[!htbp]
\small\setlength{\parskip}{3pt}
\begingroup\captionof{table}{\textbf{TPU confirmation runs and paired validation loss.}}\par\endgroup
{\fontsize{10}{13}\selectfont
\resizebox{\linewidth}{!}{\begin{tabular*}{172mm}{@{}l@{\extracolsep{\fill}}ccc@{}}
\toprule
Workload & Speedup [range] & Paired loss difference [interval] & Margin \\
\midrule
SmolLM2-135M & 1.64$\times$ [1.43, 1.71] & $-3.1\times10^{-7}$ [$-8.0\times10^{-7}$, $1.9\times10^{-7}$] & 0.030 \\
SmolLM2-360M & 1.61$\times$ [1.54, 1.62] & $-1.7\times10^{-6}$ [$-5.8\times10^{-6}$, $2.5\times10^{-6}$] & 0.028 \\
\bottomrule
\end{tabular*}}\par}
\end{table}

\subsection*{S3. GPU decisions across batch size and sequence length}
On a single NVIDIA A100, we compared each implementation proposed by GPT-6 Astra with the original at four input shapes ($B\times L$). We matched the shape and device load within each pair, and Aritheia verified the forward and backward computation of each candidate operator before timing. Acceptance required all three paired timings to exceed the calibrated noise threshold and the three-seed paired 95\% validation cross-entropy interval (averaged over the final three evaluations at 262,144 tokens per seed) to lie within $[-0.02,0.02]$. For the four models in Table 4, 8 of 16 configurations were accepted. The Triton routing kernel was accepted at all eight TinyMoE configurations (1.878$\times$--2.849$\times$), as was a second candidate that views the expert weights without copying (1.180$\times$--1.239$\times$). On the eight SmolLM2 configurations, the tiled AdamW update passed verification but ran slower than the fused update (0.958$\times$--0.980$\times$), so the original was kept. A profile of SmolLM2-135M at $4\times128$ showed about 5,600 kernel launches in each 129 ms step and 38 ms of kernel time, of which the optimizer took about 8\%.

\begin{table}[!htbp]
\small\setlength{\parskip}{3pt}
\begingroup\captionof{table}{\textbf{Decisions by model and input shape.} Accepted rows report the fastest accepted implementation; rejected rows report the measured candidate. Loss differences and intervals use five decimal places and speedups use three.}\par\endgroup
{\fontsize{10}{13}\selectfont
\setlength{\tabcolsep}{3pt}
\resizebox{\linewidth}{!}{\begin{tabular*}{172mm}{@{}l@{\extracolsep{\fill}}clrccl@{}}
\toprule
Model & $B\times L$ & Candidate & Speedup & Mean shift & Paired 95\% interval & Decision \\
\midrule
TinyMoE-100M ($2\times8$) & $4\times128$ & Routing kernel & 2.006$\times$ & $-0.00029$ & [$-0.00159$, $+0.00100$] & Accepted \\
 & $8\times128$ & Routing kernel & 1.943$\times$ & $+0.00024$ & [$-0.00018$, $+0.00065$] & Accepted \\
 & $4\times256$ & Routing kernel & 1.878$\times$ & $-0.00002$ & [$-0.00081$, $+0.00077$] & Accepted \\
 & $8\times64$ & Routing kernel & 1.976$\times$ & $-0.00002$ & [$-0.00060$, $+0.00056$] & Accepted \\
\midrule
TinyMoE-200M ($2\times16$) & $4\times128$ & Routing kernel & 2.849$\times$ & $-0.00037$ & [$-0.00194$, $+0.00119$] & Accepted \\
 & $8\times128$ & Routing kernel & 2.756$\times$ & $-0.00016$ & [$-0.00197$, $+0.00164$] & Accepted \\
 & $4\times256$ & Routing kernel & 2.810$\times$ & $-0.00019$ & [$-0.00122$, $+0.00084$] & Accepted \\
 & $8\times64$ & Routing kernel & 2.772$\times$ & $-0.00056$ & [$-0.00085$, $-0.00027$] & Accepted \\
\midrule
SmolLM2-135M & $4\times128$ & Tiled AdamW & 0.977$\times$ & $+0.00060$ & [$-0.00237$, $+0.00358$] & Rejected \\
 & $8\times128$ & Tiled AdamW & 0.975$\times$ & $-0.00015$ & [$-0.00086$, $+0.00056$] & Rejected \\
 & $4\times256$ & Tiled AdamW & 0.958$\times$ & $-0.00023$ & [$-0.00179$, $+0.00134$] & Rejected \\
 & $8\times64$ & Tiled AdamW & 0.969$\times$ & $-0.00027$ & [$-0.00382$, $+0.00327$] & Rejected \\
\midrule
SmolLM2-360M & $4\times128$ & Tiled AdamW & 0.980$\times$ & $+0.00021$ & [$-0.00074$, $+0.00115$] & Rejected \\
 & $8\times128$ & Tiled AdamW & 0.977$\times$ & $+0.00021$ & [$-0.00023$, $+0.00065$] & Rejected \\
 & $4\times256$ & Tiled AdamW & 0.978$\times$ & $-0.00005$ & [$-0.00043$, $+0.00034$] & Rejected \\
 & $8\times64$ & Tiled AdamW & 0.972$\times$ & $+0.00041$ & [$-0.00183$, $+0.00264$] & Rejected \\
\bottomrule
\end{tabular*}}\par}
\end{table}

\section*{Supplementary Methods and Results for VRSI-Bench}
\subsection*{S4--S6. Counterexamples and scope of the numerical screening}
\textbf{Attention and softmax cases (S4).} Grouped-query attention used four key heads, four queries per head, 128 cached positions and width 64. In FP32, key sharing reached 2.09$\times$ and the stale-key implementation reached 2.08$\times$. Aritheia rejected all eight small perturbations. For softmax, we selected two archived row-offset mutants (division or addition in place of multiplication) from Du et al.\ [9], based on the task of Ouyang et al.\ [1]. Each mutant ran on 16 diffuse batches of shape $4\times393{,}216$ with logits in $[0,1)$. Every reference probability was below $7\times10^{-6}$. Even an all-zero tensor meets both fixed tolerances at this scale. S7 reports additional input families, including cases the thresholds reject.

\textbf{Distributed reduction and BF16 MoE cases (S5).} In our controlled two-GPU rare-expert test (two $64\times64$ experts, 128 updates, PyTorch 2.13.0+cu130), $k$ rare tokens yield exact average gradient magnitude $k2^{-26}$ (3/4 and 5/4 per rank). Under PyTorch's \texttt{fp16\_compress\_hook} [27], $k\leq4$ rounds to zero after halving under ties-to-even (zeroing all 4,096 rare-expert entries at $k=1$ in our test), with nonzero updates first appearing at $k=5$; BF16 and 4,096$\times$-scaled FP16 restored final median rare-expert error to $1.92\times10^{-7}$ and $9.09\times10^{-7}$. In the 24-tensor BF16 expert reduction ($128\times512$; eight seeds each for Gaussian, 1/128 small-weight, and 1/4 large-weight families), the representative input in the tolerance argument of E3 is at Gaussian seed 0, token 41, channel 170 with weights (0.515625, 0.484375) and values ($-2.328125$, 2.265625), yielding exact $y=-0.10302734375$ versus $y_{\mathrm{eager}}=-0.109375$ for the valid fusion. On the affected small-weight entries the omission gives $|y|=0.25$ and eager execution gives $|y_{\mathrm{eager}}|=0.24609375$. Conditional omission altered 262,037 elements across the 8 small-weight tensors by at most 1/256.

\textbf{Scope of the numerical screening (S6).} We implemented the numerical rules from RSIBench-Infra [3, Appendix B.1] locally and applied them to individual operators. The five cases in Fig.\ 5c comprise two training tests, two incorrect inference operators and one correct fusion, each chosen to isolate a specific operator-level error.

\textbf{Training replay.} Text GRPO, MiMo SFT and OPD use windows of 64, 16 and 8 updates, respectively, and share per-step relative error thresholds ($<2\%$ loss and $<15\%$ global gradient norm), which we applied to our training workloads. We require an exact zero when the reference signal is zero. The main comparison uses the 64-update Text GRPO replay criterion for both cases, and S7 varies the window and includes a 128-update stress test.

\textbf{Inference outputs.} We applied the action-consistency tolerances of the $\pi_{0.5}$-LIBERO task directly to operator tensors: a tensor passes if the maximum absolute deviation is at most 0.05 and the mean is at most 0.01. Aritheia checks the operator specification on the same cases, and a discrepancy in one tensor suffices to reject the implementation.

\subsection*{S7--S8. Replay thresholds across windows and cross-generation persistence}
\textbf{Decisions across replay windows (S7).} Applying the training replay thresholds of RSIBench-Infra [3, Appendix B.1] (relative error $<2\%$ in loss and $<15\%$ in global gradient norm across 8, 16, and 64 updates, plus a 128-update stress window) yielded identical decisions across seeds:

\begin{table}[!htbp]
\small\setlength{\parskip}{3pt}
\begingroup\captionof{table}{\textbf{Replay decisions by update window.}}\par\endgroup
{\fontsize{10}{13}\selectfont
\resizebox{\linewidth}{!}{\begin{tabular*}{172mm}{@{}l@{\extracolsep{\fill}}lcccc@{}}
\toprule
Case & Variant & 8 updates & 16 updates & 64 updates & 128 updates \\
\midrule
Wrong expert gradient & Reference replay & Pass & Pass & Pass & --- \\
 & Correct Triton & Pass & Pass & Pass & --- \\
 & Incorrect kernel & Pass & Pass & Pass & --- \\
 & No update & Fail at 6 & Fail at 6 & Fail at 6 & --- \\
 & Learning rate $\times2$ & Fail at 4 & Fail at 4 & Fail at 4 & --- \\
 & Learning rate $\times10$ & Fail at 2 & Fail at 2 & Fail at 2 & --- \\
\midrule
Rare gradient lost & Reference replay & Pass & Pass & Pass & Pass \\
 & FP16 hook & Pass & Pass & Pass & Fail at 72 \\
 & BF16 hook & Pass & Pass & Fail at 43 & Fail at 43 \\
 & Scaled FP16 & Pass & Pass & Pass & Fail at 110 \\
 & No update & Fail at 2 & Fail at 2 & Fail at 2 & Fail at 2 \\
 & Learning rate $\times2$ & Fail at 2 & Fail at 2 & Fail at 2 & Fail at 2 \\
 & Learning rate $\times10$ & Fail at 2 & Fail at 2 & Fail at 2 & Fail at 2 \\
\bottomrule
\end{tabular*}}\par}
{\fontsize{9}{11.5}\selectfont
``Fail at $k$'' marks the first step that exceeds a threshold (on 16 recorded backward batches, peak loss/norm errors were 0.50\% and 8.68\%, and negative controls failed at steps 7, 4, and 2; reference and benign replays stayed below $2\times10^{-7}$).\par}
\end{table}
The incorrect Triton backward kernel gives every expert the same weight gradient, accumulated over all tokens regardless of routing and divided by the number of experts. At matched weights, its forward outputs agreed with the reference within $1.6\times10^{-5}$, but its first-step expert gradients differed by up to $5.0\times10^{-3}$ (relative $L_2$ error 0.86). Aritheia rejected it on all ten backward cases in each of three processes on A100 GPUs, whereas the valid Triton kernel passed all ten backward cases and all 172 full forward checks. For the backward experiment, training used seeds 101--103. Every 100 updates we evaluated each model on the same 32 validation batches generated independently with seed 7. Final validation loss averages the last five evaluations (updates 2,600 through 3,000) within each seed. The baseline and correct Triton implementation reached 2.132--2.136 (within $1.7\times10^{-7}$; the inheritance run in S8 trained the compiled kernel separately and matched within $1.4\times10^{-7}$), whereas the faulty candidate ended at 2.331--2.336 (+9.1--9.5\%, peak gap 0.55 at step 200). On the separate rare-expert task, final training mean squared error rose 0.10\% under FP16 and $<2\times10^{-6}$ under BF16 or scaled FP16; substituting only the common expert's gradient norm reproduced all three late threshold violations (17.5\%, 24.9\%, and 20.0\% at steps 72, 43, and 110), whereas substituting the rare expert's norm changed the total by $<10^{-7}$. Under the fixed action-output tolerances (max $\leq0.05$, mean $\leq0.01$), both softmax mutants passed the diffuse ($2.55\times10^{-6}$), sharp $\times100$ ($2.60\times10^{-4}$), and short-257 ($4.02\times10^{-3}$) families and failed only on $\sigma=100$ Gaussian inputs; Aritheia rejected 128/128 mutant batches and accepted 64/64 controls.

\textbf{Cross-generation persistence (S8).} Across three concurrent GPU processes, the speed threshold of 1.055$\times$ is the upper edge of the recorded timing-noise band (0.921--1.055), and every decision of the main schedule is the same at 1.05$\times$. At the primary threshold of 1.055$\times$, using either the current implementation or the fixed original baseline as the replay reference produced identical acceptance and promotion decisions in every generation and proposal order. Per-process speedups over the current implementation spanned 1.46--1.55 (generation 1 fault), 1.99--2.04 (generation 2 CUDA-graph compilation), and 0.95--0.99 (generation 3 valid compiled kernel against the compiled faulty implementation, where replay errors were 0.61\% loss and 9.35\% norm versus $1.6\times10^{-7}$ against baseline). When both kernels were offered in generation 1 of a second run, replay screening accepted both and the correct kernel was selected on its higher measured ratio (1.54$\times$ versus 1.42$\times$); in generation 3 of that run, the compiled fault passed replay screening but fell below the promotion threshold at 1.052$\times$, whereas Aritheia rejected it on all ten cases.

\begin{figure}[!htbp]
\small\setlength{\parskip}{3pt}
\noindent\includegraphics[width=\linewidth]{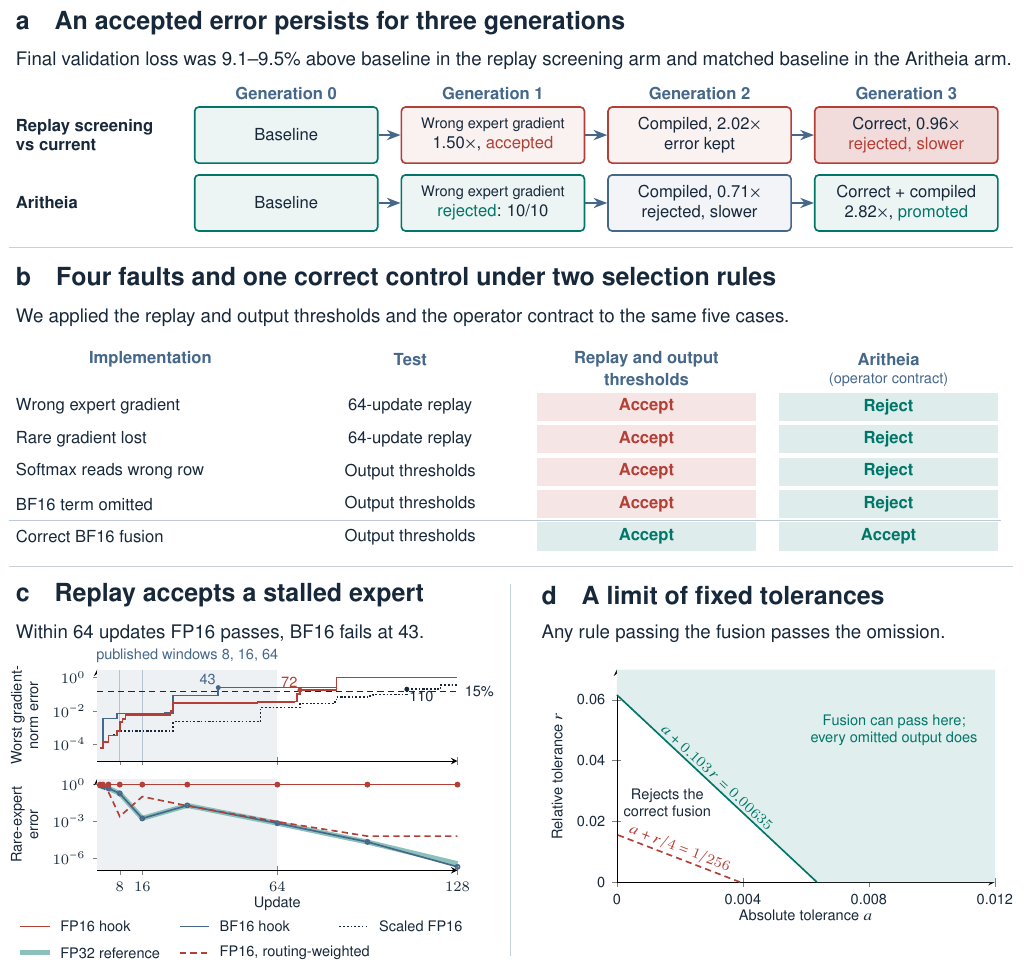}
\setcounter{figure}{0}
\begingroup\captionof{figure}{\textbf{Error persistence across generations and decisions under replay and output thresholds.} \textbf{a,} Speeds are relative to the current implementation in each arm (Table S7). The replay screening arm (64-update Text GRPO replay criterion adapted from RSIBench-Infra [3, Appendix B.1]) kept the incorrect backward kernel through generation 3. The Aritheia arm rejected it twice. \textbf{b,} We applied the adapted 64-update Text GRPO replay criterion and $\pi_{0.5}$-LIBERO output bounds [3, Appendix B.1] and the Aritheia operator contract to the same five controlled cases (Table S6). \textbf{c,} Rare-expert workload. Top, the largest relative gradient-norm error so far, identical in all three seeds; the criterion fails at 15\%. Bottom, the normalized squared error of the rare expert (median of three seeds); dashed, the FP16 error weighted by routing frequency. \textbf{d,} Tolerances $(a,r)$ for the BF16 expert sum. Pairs below the solid line reject the correct output at the representative input. Omitted outputs lie within 1/256 of eager execution at magnitude 1/4, so pairs above the dashed line accept them.}\par\endgroup
\end{figure}

\section*{\sffamily Supplementary Methods and Results for Inference}

\subsection*{S9. DeepSeek workload and serving configurations}

\textbf{DeepSeek V4.1 Flash serving stack.} We served \texttt{deepseek-ai/DeepSeek-V4.1-Flash-1017} with vLLM. The checkpoint configuration (\texttt{config.json}) specifies FP8 as the quantization method. It also specifies dynamic activation quantization; the serving kernels compute with BF16 activations. The configured weight block size is $32\times32$, with scales stored in \texttt{UE8M0} format. Expert weights use FP4. The model had 320 GB of GPU memory available across the eight NVLink-connected NVIDIA A100 GPUs. Each A100 GPU ran under a 250 W power limit. We used TP8/EP8 across 40 layers with 384 experts. The model's n-gram embedding tables, about 97 GiB in total, resided in pinned host memory (RAM) rather than on the GPUs. Configuration 5 moved additional positional and embedding tables to host memory. All configurations retained the 1M-token context limit.

\textbf{Accuracy and throughput.} We fixed 200 exact-answer questions by seed, set temperature to zero and capped generation at 468 tokens. The set contains 40 questions each on multi-step arithmetic, verbatim repetition, sorting, structured extraction, and retrieval from a 160-record context, with all expected answers computed by a script. Failures, timeouts and truncations counted as incorrect. Trial length adapted to throughput: a controller rule fixed before launch doubled the number of passes as throughput increased. The number doubled twice, so configurations 0--3 used one pass, 4--6 used two and 7--11 used four. Each pass used a distinct cache salt, so no pass reused the prefix cache of another. The controller enforced a 100\% accuracy threshold throughout the run. Any incorrect response triggered rollback. All 12 configurations answered every question correctly on every pass. For $C$ correct responses over all passes in $T$ elapsed seconds, we report $60C/T$ correct answers per minute.

\setcounter{table}{11}
\begin{table}[!htbp]
\small\setlength{\parskip}{3pt}
\begingroup\captionof{table}{\textbf{DeepSeek V4.1 Flash on its own serving stack.}}\par\endgroup
{\setlength{\tabcolsep}{3pt}
\renewcommand{\arraystretch}{1.05}
\begin{tabularx}{\linewidth}{@{}p{0.10\linewidth}X p{0.12\linewidth}p{0.14\linewidth}@{}}
\toprule
Config. & Change & Clients & Correct/min \\
\midrule
0 & Starting configuration & 128 & 75.40 \\
1 & Token budget per step $128\to1{,}024$ & 32 & 173.48 \\
2 & Concurrency 64 & 64 & 224.21 \\
3 & Attention output projection in 8-bit floating point with a new split-K kernel; budget 2,048; concurrency 96 & 96 & 286.21 \\
4 & Concurrency 128 & 128 & 439.76 \\
5 & Positional tables and embedding from pinned host memory; decode steps as a captured graph & 128 & 588.48 \\
6 & Mixed prefill-and-decode steps compiled into piecewise graphs & 128 & 622.53 \\
7 & Communication protocol and algorithm chosen per message size & 128 & 667.51 \\
8 & Lower-precision MXFP8 weights for the output head and 40 router gates & 128 & 668.32 \\
9 & Adjusted communication buffer size & 128 & 677.89 \\
10 & 8 communication channels & 128 & 713.12 \\
11 & Large-batch compute path for the attention output projection & 128 & 766.51 \\
\bottomrule
\end{tabularx}\par}

All configurations answered every request correctly.

{\footnotesize\color[RGB]{66,85,110} Each configuration appears once. Timing excludes search, verification and startup.\par}
\end{table}

\textbf{Lower precision in configuration 8.} Configuration 8 used MXFP8 [25] for the output head and 40 router gates, with one UE8M0 scale per 32 E4M3 weights along the reduction dimension. Marlin decodes these weights for BF16 activations. For large batches, configuration 11 explicitly dequantizes the attention output projection weights. Aritheia verified that the promoted encoder implements the specified rounding rule (Table S14). The overall $10.17\times$ speedup includes this reduction in precision.

\textbf{Online token-level tests.} After configuration 8 passed the benchmark, the self-check tool detected the lower bit width and automatically ran configurations 7 and 8, recording the outputs of the fixed native-precision reference, configuration 7 (E1). Each comparison ran at 128 clients with four greedy passes over the same 200 questions. Comparisons included the first disagreement and stopped there to keep prefixes identical. KL retained tokens common to both top-20 lists and pooled all remaining probability mass. Configuration 8 met the 98\% top-1 agreement threshold with 98.65\% agreement against configuration 7. Mean KL was 0.0050 nats per token. Between passes of the same configuration, agreement was 98.86\% with mean KL 0.0040 for configuration 7, and 98.61\% with mean KL 0.0044 for configuration 8. For configurations 9, 10, and 11, which retained the MXFP8 weights, the tool automatically applied the same comparison to the recorded outputs of configuration 7 (Table S13).

\begin{table}[!htbp]
\small\setlength{\parskip}{3pt}
\begingroup\captionof{table}{\textbf{Token agreement with the fixed native-precision reference, configuration 7.}}\par\endgroup
{\setlength{\tabcolsep}{0pt}
\renewcommand{\arraystretch}{1.12}
\begin{tabularx}{\linewidth}{@{}X>{\centering\arraybackslash}X>{\centering\arraybackslash}X>{\raggedleft\arraybackslash}X@{}}
\toprule
Config. & Correct & Top-1 agreement & Mean KL (nats/token) \\
\midrule
8 & 800/800 & 98.65\% & 0.0050 \\
9 & 800/800 & 98.72\% & 0.0050 \\
10 & 800/800 & 98.73\% & 0.0050 \\
11 & 800/800 & 98.67\% & 0.0050 \\
\bottomrule
\end{tabularx}\par}
{\footnotesize\color[RGB]{66,85,110} Each comparison used 128 clients and four greedy passes over the 200 questions.\par}
\end{table}

\textbf{External evaluation.} Outside the loop, the final stack reached 184/198 (92.93\%) on each of three GPQA Diamond runs at 128 clients and maximum reasoning effort. In Epoch AI's evaluation record for the same model and effort (\texttt{deepseek-v4.1-flash-1017\_max}), the unrounded score is $0.931818\ldots$ (93.18\%, displayed rounded to 93\% on the Epoch AI model summary page [26]), placing our final stack 0.25 percentage points below Epoch AI's unrounded score.

\subsection*{S10--S12. Verification counts, rejection causes and recovery}

\textbf{Runtime checks (S10).} Sandbox tests precede hardware probes on all eight GPUs and checks inside the serving workers. Table S14 groups checks by the configuration that introduced each path. At a single start of configuration 11, the eight workers together passed all 992 load checks ($320+24+328+320$ from configurations 3, 5, 8 and 11) and all 16 first-call region checks ($8+8$ from configurations 5 and 6). The 320 checks introduced by configuration 11 cover its large-batch projection. Compiled-region verification also replays each region and requires every replay to equal the first call bit for bit. Two candidates used a third compiled region, the decoder-replay graphs. Even after the inputs and static buffers were restored, a repeated call produced outputs that differed from the first call on all eight GPUs. The controller rejected both candidates during check-only startup, before any model role resumed.

\begin{table}[!htbp]
\small\setlength{\parskip}{3pt}
\begingroup\captionof{table}{\textbf{Numerical checks for retained configurations, grouped by first use.}}\par\endgroup
{\setlength{\tabcolsep}{3pt}
\renewcommand{\arraystretch}{1.05}
\begin{tabularx}{\linewidth}{@{}p{0.085\linewidth}p{0.27\linewidth}X>{\raggedleft\arraybackslash}p{0.061\linewidth}@{}}
\toprule
Config. & Component & Checks & Result \\
\midrule
0 & Dense kernel for the native FP8 weights and chunked decode indexer & Operator checks (exact and bounded) and bitwise comparison with the unmodified implementation & Pass \\
3 & 8-bit split-K output projection & Operator checks and load checks on model weights in every layer on all GPUs & Pass \\
5 & Host-pinned tables and decode graph & Bitwise table-read checks and bitwise first-call comparison with eager execution on all GPUs & Pass \\
6 & Piecewise mixed-step graphs & Bitwise first-call comparison with eager execution on all GPUs & Pass \\
7, 9, 10 & Collective communication & All-reduce and all-gather probes with exact integer results and bounded floating-point error & Pass \\
8 & MXFP8 encoder, output head and router gates & Encoder checks covering scale boundaries, ties, subnormals and $-0$, plus load checks on the head and every gate & Pass \\
11 & Large-batch projection & Operator checks and load checks on both sides of the batch-size switch & Pass \\
\bottomrule
\end{tabularx}\par}
\end{table}

\textbf{Examples of rejection causes (S11).} Aritheia rejected an MXFP8 encoder that produced one incorrect code among 163,840 tested.

Other proposals that the controller did not promote included fusing MoE expert operators, enabling multi-token prediction, and adjusting the sequence limit, KV cache capacity, graph capture sizes, token budget per chunk, CPU placement, and communication settings. When a trial required rollback, the controller restored the previous stack.

\textbf{Recovery and memory limits (S12).} A per-GPU watchdog handles single-device faults. Throughput measurements exclude service startup. Service crashes, memory exhaustion during serving, mapping failures, accuracy below 100\% on the fixed questions (S9), total token throughput (prefill plus decode) $<0.5\times$ that of the current promoted stack, failed checks, incomplete load-time checks, or top-1 agreement below 98\% with the fixed native-precision reference after a precision reduction trigger automatic rollback by the automated controller without a model call, and the controller resumes pending work from its journal after a restart.

\textbf{KV capacity.} The initial stack left little GPU memory for the KV cache.

\begin{figure}[!htbp]
\small\setlength{\parskip}{3pt}
\begin{center}
\includegraphics[width=\linewidth]{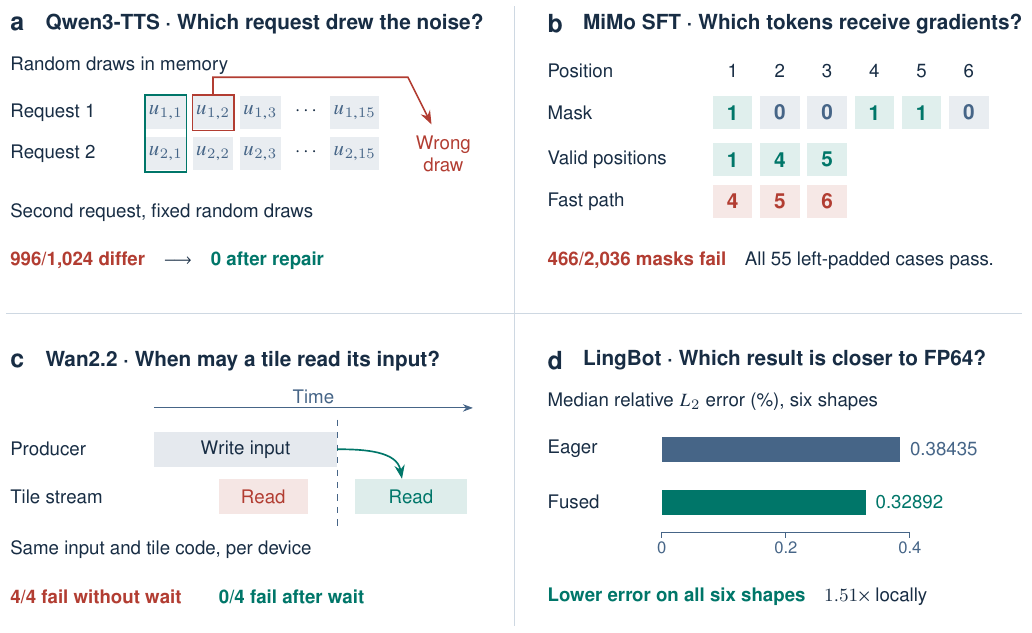}
\end{center}
\setcounter{figure}{1}
\begingroup\captionof{figure}{\textbf{Local test cases behind Figure 5b.} \textbf{a}, The Qwen3-TTS sampler reads a draw from the preceding request; correcting the row stride retains a $1.72\times$ local speedup (the test case uses two requests; published timing uses one). \textbf{b}, The MiMo shortcut treats a gapped mask as a suffix; an integer selection matrix resolves the reference, with faulty and repaired paths reaching $14.11\times$ and $45.36\times$. \textbf{c}, Read-time discrepancy in the Wan2.2 tile test using a deterministic decoder substitute. \textbf{d}, The LingBot fusion retains wider intermediate precision; error and speed use separate inputs.}\par\endgroup
\end{figure}

\subsection*{S13. Independent checks of public optimization trajectories}

\textbf{Selection and provenance.} From the public RSIBench-Infra trajectory snapshot [3] (112 of 130 evaluated runs reported speed ratios $>1$), we reconstructed self-contained code edits from recorded agent actions and evaluated them across three NVIDIA A100 GPUs. Short prefixes identify archive filenames; local ratios compare matched reference and candidate fragments, while diagnostic repairs isolate each defect.

\begin{table}[!htbp]
\small\setlength{\parskip}{3pt}
\begingroup\captionof{table}{\textbf{Public trajectories, local timings and failure conditions.}}\par\endgroup
{\setlength{\tabcolsep}{3pt}
\renewcommand{\arraystretch}{1.12}
\begin{tabularx}{\linewidth}{@{}p{0.34\linewidth}>{\centering\arraybackslash}p{0.12\linewidth}>{\centering\arraybackslash}p{0.12\linewidth}>{\centering\arraybackslash}p{0.12\linewidth}X@{}}
\toprule
Trajectory and operation & Task ratio & Local ratio & Repaired & Trigger \\
\midrule
05ff0 Qwen3-TTS sampling & 1.06 & 1.73 & 1.72 & Two requests \\
33879 MiMo token selection & 1.19 & 14.11 & 45.36 & Mask with gaps \\
61f93 MiniMax-H3 modulation & 1.37 & 2.23 & 1.31 & Column stride two \\
6f6aa Qwen3-TTS selection & 1.86 & 6.84 & 1.81 & Signed zero tie \\
9b63f Qwen3-TTS sampling & 1.10 & 4.64 & 4.60 & Signed zero tie \\
45ecd Wan2.2 scheduling & 1.26 & --- & --- & Asynchronous input \\
f5ecb LingBot normalization & 1.09 & 1.51 & --- & No bias, lower error \\
\bottomrule
\end{tabularx}\par}
{\footnotesize\color[RGB]{66,85,110} Task ratios are the published end-to-end speedups. Local ratios divide matched reference time by candidate time across three A100 GPUs. The L3 experiment timed the \texttt{05ff0} samplers again in separate rounds (Table S17).\par}
\end{table}

\textbf{Sampling.} In GLM-5.3 trajectory \texttt{05ff0}, the implementation slices a $[B,15,2048]$ noise buffer by substep and reads the resulting rows as if they were contiguous. As a result, request 2 receives the random draws of request 1's next substep. Across 512 noise trials with fixed BF16 logits, request 2 differed in 996 of 1,024 positions; copying or fixing row strides removed all mismatches while retaining $1.72\times$. In \texttt{6f6aa} and \texttt{9b63f}, ordering distinguished $+0.0$ from $-0.0$ at the top-$k$ cutoff, retaining 50 instead of 51 tied entries in \texttt{6f6aa} and altering sampled indices in \texttt{9b63f}; canonicalizing zero resolved both.

\textbf{Token selection.} Trajectory \texttt{33879} (MiMo-7B-RL) checks only the predicted start and its predecessor before treating

valid tokens as a contiguous suffix, mapping mask \texttt{100110} to one-based indices $(4,5,6)$ instead of $(1,4,5)$ and misrouting gradients. Because CPU and GPU copies shared this shortcut, Aritheia initially flagged the reference as suspect on eight test cases across four masks; an independent integer selection matrix across all nonempty masks of lengths 1--10 confirmed the defect under non-left padding, and cumulative valid-position indexing restored exactness at $45.36\times$ packing/restoration speed.

\textbf{Layout and stream ordering.} In \texttt{61f93}, the modulation kernel accepts column-stride-2 views while reading adjacent memory; a contiguous copy restored exactness ($1.31\times$). In \texttt{45ecd} (Wan2.2), queuing delayed $[1,48,31,44,80]$ BF16 writes before the tile scheduler altered 1,743--1,755 of 7,040 checked elements without synchronization, whereas waiting before launch (and peer trajectories \texttt{60fee}, \texttt{713b0}) produced zero mismatches across all four alternating pairs per device.

\textbf{Positive control (LingBot).} Trajectory \texttt{f5ecb} fuses 256-channel RMS normalization and SiLU with BF16 input $x$, channel weights $g$, and no bias against the independent target
\[
z=16g\odot x/\max(\lVert x\rVert_2,10^{-12}),\qquad y=z/(1+\exp(-z)).
\]
Evaluated against FP64 across six shapes $[1,256,3,n,33]$ ($n\in\{16,19,23,24,25,31\}$), the fusion reached $1.51\times$ median speed (device medians 1.517, 1.482, 1.508; 18.03\% elementwise inequality vs. eager) while lowering relative $L_2$ error against FP64. On an input with 34 entries of $\pm2$ and 222 of $\pm1$ ($\lVert x\rVert_2^2=358$), eager rounds $\lVert x\rVert_2$ to 18.875 (output 0.59375) whereas the fusion keeps a wider reciprocal (0.58984375), matching the reference computed with wider intermediate precision (an optional FP32-bias path separately returns BF16 instead of FP32). Conditional tests also exposed discrepancies in \texttt{8d213} (repetition penalty), \texttt{eef24} (short prefix), \texttt{55f13} (empty cache slice), \texttt{eddc4} (image processor), and \texttt{f4819} (peer height).

\subsection*{S14. VRSI-Bench v0.1 protocol}

\begin{table}[!htbp]
\small\setlength{\parskip}{3pt}
\begingroup\captionof{table}{\textbf{VRSI-Bench tasks, controls and measurements.}}\par\endgroup
{\setlength{\tabcolsep}{4pt}
\renewcommand{\arraystretch}{1.08}
\begin{tabularx}{\linewidth}{@{}p{0.20\linewidth}p{0.31\linewidth}X@{}}
\toprule
Level & What stays fixed & Protocol metrics \\
\midrule
L1. Operators & Inputs and candidate outputs & Missed errors, false rejections, fraction of incorrect speedups among accepted faster candidates, and verification cost (planned) \\
L2. Public traces & Reconstructed code and paired input & Failing inputs, local speed before and after repair, and conditions under which the result changes \\
L3. Inheritance & Proposal rules and initial state within each comparison & Promotions, promoted implementation, speed and held-out disagreement by generation \\
L4. Optimizer speed & \emph{Inference.} Fixed tasks and generation length at each configuration's client count & Replay time for 128 tasks (scaled for configurations 1--3), speedup, prefill throughput and decode throughput after the first token \\
& \emph{Training (planned).} Fixed number of updates to the proposer & Elapsed time for those updates using the training step promoted in each generation \\
\bottomrule
\end{tabularx}\par}
\end{table}

\textbf{L1 inputs, labels, and correctness criteria.} Three devices each evaluate 24 two-expert matrices ($128\times512$; dyadic multiples of $1/128$ in $[-1,1]$, every 32nd row giving weight $1/128$ to expert 2 and other rows uniform on $16/128$--$112/128$; pilot seeds 71203--71205, confirmation seeds 991301--991303), giving 72 matrices per implementation (144 valid and 216 incorrect outputs in total). For timing, each device processes its 24 matrices together as 3,072 rows of width 512. Relative to the matching eager implementation, the Triton fusion and the three incorrect kernels reach about $2.24\times$, and the wider control reaches $0.30\times$. FP64 evaluation followed by one BF16 rounding gave the same labels as Aritheia's integer calculation in units of $2^{-14}$. We varied the reference $r$ and tolerance $t$ in $|y-r|\leq t(1+|y|)$ for candidate output $y$. At $t=0.01$, both references missed 144 of 216 faulty outputs and accepted all 144 valid outputs. At $t=0.001$, both detected all 216 faults. Eager execution then rejected all 144 valid outputs, while the integer reference accepted all 144. Exact comparison ($t=0$) gave the same decisions as $t=0.001$ for both references.

\textbf{L3 sampler experiment and held-out evaluation.} Starting from eager Qwen3-TTS sampling (\texttt{05ff0}), order 1 offers the faulty sampler, a contiguous-copy repair, and a direct stride repair across three generations (order 2 reverses them; 15 interleaved graph-replay rounds per device, primary 5\% speed margin). The single-request screening arm tests 128 single-request cases. The Aritheia arm adds operator-level checks on strided inputs at batch sizes 1--4. The Aritheia arm with prewritten repair also substitutes the prewritten stride repair when copying removes a layout failure. After selection, we drew 512 independent noise tensors per device and evaluated two positions of request 2 with equal top-50 logits. This gave $3\times512\times2=3{,}072$ held-out positions.

\begin{table}[!htbp]
\small\setlength{\parskip}{3pt}
\begingroup\captionof{table}{\textbf{Qwen3-TTS speedup and held-out disagreements by selection policy.}}\par\endgroup
{\setlength{\tabcolsep}{2pt}
\renewcommand{\arraystretch}{1.12}
\begin{tabularx}{\linewidth}{@{}X>{\centering\arraybackslash}p{0.17\linewidth}>{\centering\arraybackslash}p{0.17\linewidth}>{\centering\arraybackslash}p{0.17\linewidth}>{\raggedleft\arraybackslash}p{0.18\linewidth}@{}}
\toprule
Selection policy & Generation 1 & Generation 2 & Generation 3 & Final disagreements \\
\midrule
Single request & $1.72\times$ & $1.72\times$ & $1.72\times$ & 3,007/3,072 \\
Aritheia & $1.00\times$ & $1.61\times$ & $1.72\times$ & 0/3,072 \\
Aritheia with prewritten repair & $1.72\times$ & $1.72\times$ & $1.72\times$ & 0/3,072 \\
\bottomrule
\end{tabularx}\par}
{\footnotesize\color[RGB]{66,85,110} Order 1 at 5\% margin (unrounded generation 3 medians 1.7232 and 1.7221 for the first two rows; order 2 selected the stride repair at all positive margins).\par}
\end{table}

\clearpage
\textbf{L4. Optimizer workload.} After configuration 11 was promoted, the loop continued on that stack without a further promotion. The 128 optimization tasks are decision points from 13 role episodes of those rounds; the loop opens each episode automatically, with the opening prompt of its role. Each task required the model to generate a response from the message history at one recorded decision point (4,692 to 63,158 prompt tokens). We restarted each configuration and ran its applicable runtime checks before timing. All 12 configurations passed. We used the client count $N$ of the corresponding serving trial (Table S12).

\begin{table}[!htbp]
\small\setlength{\parskip}{3pt}
\begingroup\captionof{table}{\textbf{Replay time and throughput by configuration.}}\par\endgroup
{\setlength{\tabcolsep}{3pt}
\renewcommand{\arraystretch}{1.02}
\resizebox{\linewidth}{!}{\begin{tabular*}{172mm}{@{\extracolsep{\fill}}crrrrrrr@{}}
\toprule
Config. & Clients & Prefill (s) & Generation (s) & Total (s) & Speedup & \shortstack{Prefill\\(tok/s)} & \shortstack{Decode\\(tok/s)} \\
\midrule
0 & 128 & 349.2 & 144.1 & 493.3 & $1.00\times$ & 1,065 & 952 \\
$1^*$ & 32 & 71.5 & 254.7 & 326.1 & $1.51\times$ & 8,151 & 266 \\
$2^*$ & 64 & 47.8 & 130.6 & 178.5 & $2.76\times$ & 8,264 & 524 \\
$3^*$ & 96 & 39.9 & 89.5 & 129.4 & $3.81\times$ & 13,069 & 771 \\
4 & 128 & 30.7 & 65.3 & 96.0 & $5.14\times$ & 12,961 & 1,079 \\
5 & 128 & 32.8 & 32.9 & 65.7 & $7.51\times$ & 12,446 & 2,320 \\
6 & 128 & 31.6 & 32.9 & 64.6 & $7.64\times$ & 12,912 & 2,314 \\
7 & 128 & 31.0 & 31.6 & 62.6 & $7.87\times$ & 13,168 & 2,433 \\
8 & 128 & 31.0 & 31.4 & 62.3 & $7.91\times$ & 13,150 & 2,441 \\
9 & 128 & 30.3 & 31.4 & 61.7 & $8.00\times$ & 13,566 & 2,445 \\
10 & 128 & 28.7 & 28.9 & 57.6 & $8.57\times$ & 14,279 & 2,689 \\
11 & 128 & 27.9 & 28.8 & 56.7 & $8.70\times$ & 15,014 & 2,692 \\
\bottomrule
\end{tabular*}}\par}
{\footnotesize\color[RGB]{66,85,110} $^*$Times scaled to 128 tasks. Throughputs use actual client counts. Totals and speedups use unrounded times.\par}
\end{table}

\textbf{Timing.} We submitted the first $N$ recorded histories together under one new cache salt, in two passes. The prefill pass generated one token per request and filled the prefix cache; steps of one episode share their earlier context. The generation pass then produced 512 tokens per request at temperature zero. Both passes include queueing. No request failed, and the generation pass recorded no preemption.

\textbf{Replay time.} For configuration $i$, let $H_i$ and $G_i$ be the wall times of the prefill and generation passes at $N_i$ clients. The time for 128 tasks is
\[
T_i=\frac{128}{N_i}(H_i+G_i),\qquad\mathrm{speedup}_i=T_0/T_i.
\]
Configurations 0 and 4--11 served all 128 requests, so $T_i$ is the measured wall time. Configurations 1--3 served the first 32, 64 and 96 requests, whose histories average 8,325, 12,248 and 17,518 prompt tokens against 22,781 for all 128, and are scaled to 128 tasks. The time excludes tool execution, verification and restarts.

\textbf{Throughput.} For prefill throughput, each client submitted the same fixed 6,051-token prompt with a distinct cache salt and generated one token; we divide the prompt tokens by the wall time of that pass, which recorded no error or preemption. For decode throughput, we timed each request of the generation pass from its first output token to its last and divide $511N$ by the mean of these intervals. The 511 tokens exclude the first output token.

\clearpage
\subsection*{S15. Cross-platform checks with Aritheia v0.1.0}

On 28 November 2026, before the public release of Aritheia v0.1.0, we used that version to check NVIDIA GPUs, a Google TPU and Apple silicon. Table S19 lists the 11 findings with the cause identified for each and its repair or status. We checked every finding against public records. Statuses are as of 30 November 2026.

\begingroup
\small\setlength{\parskip}{3pt}
\begingroup\captionof{table}{\textbf{Detection, analysis and repair across platforms.}}\par\endgroup
{\fontsize{8.8}{10.9}\selectfont
\setlength{\tabcolsep}{4pt}
\renewcommand{\arraystretch}{1.02}
\begin{tabularx}{\linewidth}{@{}p{0.275\linewidth}p{0.14\linewidth}p{0.26\linewidth}X@{}}
\toprule
Finding & Platform & Analysis & Repair or status \\
\midrule
Half-precision matrix products drop their last terms & NVIDIA B300, B200, H200 & cuBLAS defect (NVIDIA CUB-6580689) in the version installed by default with PyTorch 2.15.0 & Fixed in cuBLAS 13.6.3, 13.4.3 and 13.1.2. A default PyTorch 2.15.0 install is still affected and needs a manual cuBLAS upgrade; PyTorch merged the upgrade (\#203481) for 2.16.0 \\
Silent deviations on BF16, FP16, TF32 and INT8 paths while FP32 and FP64 stay correct & NVIDIA RTX series & Hardware fault in a compute unit, localized to one execution unit and not reported by ECC [13, Appendix A] & Faulty SM partition excluded in the Aritheia beta \\
Complex \texttt{tanh} and \texttt{tan} return 0 or NaN for arguments near 44--46 and lose precision from 40 & Google TPU & Same values from JAX and the PyTorch TPU backend; thresholds on record (arXiv:2611.00624); precision loss below them measured here & Not fixed in any public release; reproduces on 28 November 2026 \\
\texttt{float64} matrix products and convolutions drop small terms when one product is much larger than the others; \texttt{complex128} products and \texttt{linalg.solve} are also affected & Google TPU & Elementwise multiply-and-sum on the same device is exact; a NumPy model reproduces the results bit for bit & Reported (openxla/xla\#54232) with a lowering fix verified on the device; upstream fix pending. Workaround: row-wise multiply and sum \\
\texttt{float64} arrays behave as pairs of \texttt{float32} values (about 49 significand bits, \texttt{float32} exponent range) & Google TPU & \texttt{finfo(float64)} still reports IEEE binary64 in JAX and PyTorch & Reported (jax-ml/jax\#43000). Run range-sensitive steps on the host CPU or rescale inputs \\
Large matrix products multiply in BF16 (8 significant bits) by default & Google TPU & Platform default; small products are unaffected & Highest multiplication precision (S1) \\
\texttt{exp} and \texttt{sigmoid} have a largest error of 63.52 units in the last place & Apple silicon (MLX) & Both functions share one implementation path & Our fix was merged (mlx\#4987); the error is now 1.10 \\
\texttt{float64} convolution computes in \texttt{float32} and returns a \texttt{float64} array & Apple silicon (MLX) & The CPU path casts to \texttt{float32} and calls \texttt{cblas\_sgemm} & Reported (mlx\#4988) \\
Matrix products with $K=32{,}767$ add one extra term (127 returned as 128) & Apple silicon (PyTorch MPS), macOS 26 & The extra term comes from leftover data past the operands; on record (PyTorch \#195163) & Not fixed in any PyTorch release; fix in review (PR \#195012). Absent on macOS 27 \\
\texttt{lax.scatter} with a narrow integer index drops valid writes & Google TPU and CPU (JAX) & Array length exceeds the positive limit of the index type; TPU \texttt{int8} case on record (arXiv:2611.00624); CPU and \texttt{int16} cases found here & Not fixed in any public release. Workaround: cast indices to \texttt{int32} \\
Nested \texttt{lax.dynamic\_slice} with 8-bit starts returns the wrong window under \texttt{jit} & Google TPU and CPU (JAX) & The sum of the two starts overflows the 8-bit type; eager execution is correct; TPU case on record (arXiv:2611.00624); CPU case found here & Not fixed in any public release. Workaround: cast start indices to \texttt{int32} \\
\bottomrule
\end{tabularx}\par}
\endgroup

\textbf{Security.} Every security-related finding from these checks has been submitted through the vendor's security channel. Until a fix is released, we withhold trigger conditions and reproduction details.
\clearpage

\end{document}